\documentclass[10pt,twocolumn,letterpaper]{article}

\usepackage[pagenumbers]{cvpr}      

\usepackage{multirow}

\usepackage{graphicx}
\usepackage{amsmath}
\usepackage{amssymb}
\usepackage{tikz}
\usepackage{adjustbox}
\usetikzlibrary{calc}
\usepackage{caption}
\usepackage{subcaption}
\usepackage{cuted}
\usepackage[percent]{overpic}
\usetikzlibrary{arrows.meta}
\usetikzlibrary{positioning,decorations.pathreplacing}

\newcommand{\sagie}[1]{\textbf{\color{cyan!70!black}[Sagie: #1]}} 

\usepackage{xcolor}

\definecolor{methodblue}{RGB}{44,92,138}
\definecolor{methodpurple}{RGB}{106,56,141}
\definecolor{methodgreen}{RGB}{25,107,36}
\definecolor{methodpurplelight}{RGB}{254,253,255}

\definecolor{methodred}{RGB}{170,0,0}
\usepackage{etoolbox}

\definecolor{cvprblue}{rgb}{0.21,0.49,0.74}
\usepackage[pagebackref,breaklinks,colorlinks,allcolors=cvprblue]{hyperref}

\renewcommand{\figureautorefname}{Fig.}
\providecommand{\subfigureautorefname}{Fig.}
\renewcommand{\subfigureautorefname}{Fig.}

\newcommand{\FigureRef}[1]{%
  \begingroup
  \renewcommand{\figureautorefname}{Figure}%
  \renewcommand{\subfigureautorefname}{Figure}%
  \autoref{#1}%
  \endgroup
}

\providecommand{\sagie}[1]{}
\providecommand{\tal}[1]{}

\def\confName{CVPR}
\def\confYear{2027}

\title{Same Pose, Different Pieces: Aligning and Canonicalizing Partial Point Clouds Across Object Categories via Semantically Guided SO(3)-Equivariant Pooling}

\author{
Roy Amoyal$^{*1,2}$ \qquad
Ianir Ideses$^{1}$ \qquad
Sagie Benaim$^{1,3}$ \qquad
Tal Darom$^{1}$\\[0.15em]
{\small $^{1}$Amazon Prime Video \quad
$^{2}$Ben-Gurion University of the Negev \quad
$^{3}$The Hebrew University of Jerusalem}\\[0.15em]
{\small Project page: \href{https://royamoyal.github.io/SamePoseDifferentPieces/}{\nolinkurl{https://royamoyal.github.io/SamePoseDifferentPieces}}}
}

\makeatletter
\patchcmd{\@maketitle}{\vskip .375in}{\vskip .22in}{}{\PackageWarning{main}{maketitle patch 1 failed}}
\patchcmd{\@maketitle}{\vspace*{24pt}}{\vspace*{14pt}}{}{\PackageWarning{main}{maketitle patch 2 failed}}
\patchcmd{\@maketitle}{\vspace*{12pt}}{\vspace*{2pt}}{}{\PackageWarning{main}{maketitle patch 3 failed}}
\def\abstract{%
   \iftoggle{cvprpagenumbers}{}{\thispagestyle{empty}}%
   \centerline{\large\bf Abstract}%
   \vspace*{1pt}\noindent%
   \it\ignorespaces%
}
\makeatother

\begin{document}
\twocolumn[{%
\renewcommand\twocolumn[1][]{#1}%
\maketitle
\begin{center}
    \centering

    \begin{tikzpicture}

        \node[anchor=south west, inner sep=0] (img) at (0,0) {
            \includegraphics[
                width=\textwidth,
    trim={10cm 0 10cm 0},
    clip
            ]{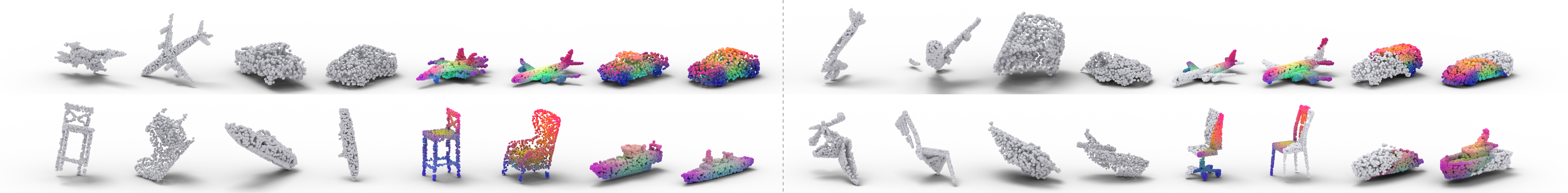}
        };

        \node[
            anchor=north,
            font=\scriptsize\bfseries
        ] at ($(img.north west)!0.25!(img.north east)+(-2.1cm,3mm)$) {
            Unaligned Full Shapes
        };

        \node[
            anchor=north,
            font=\scriptsize\bfseries
        ] at ($(img.north west)!0.25!(img.north east)+(2cm,2.9mm)$) {
            Aligned Full Shapes
        };

        \node[
            anchor=north,
            font=\scriptsize\bfseries
        ] at ($(img.north west)!0.25!(img.north east)+(6.65cm,3mm)$) {
            Unaligned Partial Shapes
        };

        \node[
            anchor=north,
            font=\scriptsize\bfseries
        ] at ($(img.north west)!0.25!(img.north east)+(10.85cm,3mm)$) {
            Aligned Partial Shapes
        };

    \end{tikzpicture}

    \vspace{-2mm}

    \captionof{figure}{
    Cross-instance and cross-category alignment of full shapes and partial shapes
    under low- and zero-overlap settings. Aligned objects are colored by the
    DINO-based features predicted by our method. For partial-shape alignment, we
    additionally visualize the aligned full object, with only the observed partial
    colored, for clarity.
    }
    \label{fig:teaser}

\end{center}
}]

{\renewcommand{\thefootnote}{\fnsymbol{footnote}}\footnotetext[1]{Work was done during an internship at Amazon.}}
\begin{abstract}
3D registration is a long-standing problem in computer vision,
yet most existing methods assume observations of the same
underlying geometry.
Aligning different instances, both within and across object categories, is particularly challenging: geometry varies, and partial observations may share little or no visible structure.
We tackle cross-instance and cross-category point-cloud alignment
over the full $\mathrm{SO}(3)$ rotation space, using only geometry coordinates
and without requiring overlapping regions or explicit point
correspondences.
Our key insight is that successful alignment requires understanding
both \textbf{\textit{what}} structures are observed and
\textbf{\textit{how}} they are oriented.
We learn to infer semantic features directly from geometry, even
for partial observations containing spatially disconnected regions,
and combine them with $\mathrm{SO}(3)$-equivariant geometric features
through novel semantically guided pooling.
The resulting representations enable correspondence-free,
feed-forward pairwise alignment via closed-form Procrustes.
For single-object canonicalization, we introduce a
learnable canonical feature reference, jointly optimized with
the equivariant representation, enabling independent alignment
to a shared canonical frame through the same mechanism.
On ShapeNetCore, our pairwise approach reduces partial-to-partial
macro median rotation error from $123.5^\circ$ to $8.2^\circ$
and improves Acc@15$^\circ$ from $0.7\%$ to $70.4\%$.
Our canonicalization approach achieves $3.4^\circ$ median error
and $82.9\%$ Acc@15$^\circ$.
A single pairwise model trained on mixed-category
pairs enables direct alignment across 55 cross-category combinations,
achieving $2.4^\circ$ median error and $90.3\%$ Acc@15$^\circ$
on complete objects, and $9.9^\circ$ and $66.8\%$ on partial
observations, without independent canonicalization.
We further demonstrate robustness to near-opposite viewpoints
and zero-shot transfer to real scans.
\end{abstract}

\section{Introduction}
\label{sec:intro}

3D registration is a fundamental problem in computer vision and robotics, with applications in reconstruction, localization,
mapping, and object manipulation. Aligning different object instances can further support
category-level pose reasoning in LiDAR-based perception and grasp orientation transfer to novel objects. In this work, we introduce, to our knowledge, the first method for \emph{direct pairwise partial-to-partial alignment between different object instances, both within and across object categories, under arbitrary $\mathrm{SO}(3)$ rotations,
using only point-cloud geometry}, namely 3D point coordinates without RGB or texture. That is, given two partial point clouds depicting different object instances, potentially from different categories, our goal is to estimate the relative rotation that brings their orientations into agreement under a shared canonical frame convention (\autoref{fig:teaser}).
We also introduce a
learnable canonical feature reference for
independent single-object canonicalization. 

Unlike same-instance registration, different object instances are generally not related by a single rigid or similarity transformation. Variations in geometry and part structure make
pointwise correspondences ambiguous or absent, especially across object categories, where corresponding parts may not exist despite a shared orientation convention.
Partial observations further compound these challenges: even similar viewpoints may reveal different structures, while larger viewpoint changes can leave little or no
shared visible structure, even within the same category.

Existing pairwise registration methods
~\cite{zhou:ECCV:2016:FGR,
Choy:ICCV:2019:FCGF,
yew:CVPR:2022:regtr,
Qin:CVPR:2022:GeoTransformer}
primarily align observations of the same underlying
geometry.
This remains the prevailing setting even for
methods addressing low or zero overlap
~\cite{Huang:CVPR:2021:Predator,
Yu:NeurIPS:2021:CoFiNet,
Yan:TVCG:2022:CTFNet},
cross-domain generalization
~\cite{Seo:ICCV:2025:BUFFERX,
Pan:ECCV:2026:RAP},
and correspondence-free registration
~\cite{Zhu:CoRL:2022:EquivReg}.
Recent generative approaches also explore registration
and shape assembly through learned point flows
~\cite{Sun:NeurIPS:2025:RPF,Pan:ECCV:2026:RAP},
but do not target category-level alignment of geometrically distinct instances.
GSA~\cite{Amoyal:CVPR:2026:GSA}
addresses cross-instance registration, but requires
multi-view RGB images and reconstructed
3D Gaussian Splatting (3DGS) models.

For canonicalization, self-supervised approaches
~\cite{Li:NeurIPS:2021:EquiPose,
Sajnani:CVPR:2022:ConDor,
Kim:ICML:2023:CHOIR}
do not exploit available ground-truth orientations
that could improve alignment accuracy.
Moreover, some achieve their best results with category-specific training, while others
~\cite{Zheng:CVPR:2023:HSPose,
Du:TIM:2025:SE3Pose}
require category labels at inference.
Category-agnostic canonicalization remains challenging for partial observations
under arbitrary $\mathrm{SO}(3)$ rotations.

Our central insight is that both pairwise alignment and single-object canonicalization under partial observations require understanding \emph{what} structures are observed while preserving \emph{how} they are oriented. Our framework therefore combines two complementary representations. A 3D semantic predictor, trained under arbitrary rotations, infers approximately rotation-invariant DINO-derived descriptors directly from point-cloud geometry. In parallel, an $\mathrm{SO}(3)$-equivariant geometric encoder extracts local vector features that preserve orientation information. We combine these representations through \emph{semantically guided equivariant pooling}, where the predicted semantics guide the aggregation of local equivariant features into a global, orientation-aware representation. This representation supports both pairwise alignment between geometrically distinct instances, even across categories, and single-object canonicalization from partial observations.

We instantiate this representation in two complementary formulations. In the \emph{pairwise} formulation, the semantically guided global representations of two inputs are aligned with a closed-form solver~\cite{Umeyama:TPAMI:1991} to recover their relative rotation. In the \emph{canonical} formulation, we introduce a learnable latent canonical feature reference, shared across instances and categories and optimized jointly with the network. A key architectural insight is that this reference itself serves as a learnable global canonical representation and can be fed directly into the same closed-form solver in place of a second object representation. This converts the pairwise alignment mechanism into a single-object canonicalizer: each object is independently aligned to the learned reference, yielding globally consistent relative rotations.

We evaluate our method on complete and partial depth observations
from ShapeNetCore~\cite{chang:Arxiv:2015:Shapenet},
and assess zero-shot transfer to real OmniObject3D~
\cite{Wu:CVPR:2023:OmniObject3D} scans.
On ShapeNetCore partial observations, our pairwise formulation
reduces macro median rotation error from $123.5^\circ$
(EquivReg~\cite{Zhu:CoRL:2022:EquivReg}) to $8.2^\circ$,
while our canonicalization approach achieves $3.4^\circ$
absolute error, compared with $25.4^\circ$ for the
strongest baseline.
Furthermore, a single pairwise model trained on mixed-category
pairs directly aligns partial observations across object
categories, achieving $9.9^\circ$ median error.
Its cross-category accuracy remains close to its
same-category performance.
A controlled viewpoint study shows stable accuracy even under near-opposite viewing directions.

Our main contributions are:
\begin{itemize}
\item To our knowledge, we are the first to address
    \emph{pairwise partial-to-partial point-cloud registration across different object instances,
    both within and across categories, under arbitrary
    $\mathrm{SO}(3)$ rotations},
    without requiring 
    geometric overlap, or shared visible semantic parts.

    \item We learn to infer approximately rotation-invariant
    semantic descriptors from partial point-cloud geometry,
    including spatially disconnected regions, and introduce
    \emph{semantically guided equivariant pooling} to combine
    them with local $\mathrm{SO}(3)$-equivariant
    geometric features for correspondence-free alignment.

    \item We introduce a \emph{learnable latent canonical
    feature reference}, shared across instances and categories,
    enabling independent canonicalization of partial point clouds
    through closed-form feature alignment, without a learned
    pose-regression head.
    
    \item We curate challenging evaluation benchmarks from
    ShapeNetCore and real OmniObject3D scans, demonstrating
    substantial improvements in partial-to-partial alignment
    and canonicalization, robustness to viewpoint variation,
    cross-category alignment, and zero-shot synthetic-to-real
    transfer.
\end{itemize}

\section{Related Work}
\label{sec:related}
\noindent{\textbf{Pairwise 3D Registration and Cross-Instance Alignment.}}
Classical methods such as ICP~\cite{Besl:SensorFusion:1992:ICP}
and FGR~\cite{zhou:ECCV:2016:FGR} estimate rigid
transformations through geometric correspondences,
while TEASER++~\cite{Yang:TRO:2021:TEASER}
and KISS-Matcher~\cite{Lim:ICRA:2025:KISSMatcher}
improve robustness to outliers.
Learning-based methods
~\cite{Choy:ICCV:2019:FCGF,Wang:ICCV:2019:DCP,
Choy:CVPR:2020:DGR,yew:CVPR:2022:regtr,
Qin:CVPR:2022:GeoTransformer}
learn geometric features and correspondence estimation.
To address partial observations and low overlap,
Predator~\cite{Huang:CVPR:2021:Predator},
CoFiNet~\cite{Yu:NeurIPS:2021:CoFiNet}, and
Lepard~\cite{Li:CVPR:2022:Lepard}
improve matching between overlapping regions,
while RoITr~\cite{Yu:CVPR:2023:RoITr} and
PARE-Net~\cite{Yao:ECCV:2024:PARENet}
leverage rotation-invariant or equivariant features.
BUFFER~\cite{Ao:CVPR:2023:BUFFER} and
BUFFER-X~\cite{Seo:ICCV:2025:BUFFERX}
further improve efficiency and cross-domain
generalization through geometric matching.
Semantic guidance was also explored:
SemReg~\cite{Fung:ECCV:2024:SemReg}
uses image-derived semantic features, while
ML-SemReg~\cite{Yan:ECCV:2024:MLSemReg}
uses 3D segmentation to improve
correspondence estimation between overlapping scans.

Beyond correspondence-based registration,
EquivReg~\cite{Zhu:CoRL:2022:EquivReg}
directly aligns global $\mathrm{SO}(3)$-equivariant
representations, while generative methods
~\cite{Jiang:NeurIPS:2023:DiffusionReg,
Sun:NeurIPS:2025:RPF,Pan:ECCV:2026:RAP}
explore diffusion- and flow-based registration
and shape assembly.
These methods
primarily address observations of the same underlying
geometry or assembly of complementary parts.
Cross-instance alignment was also explored by
Goodwin et al.~\cite{Goodwin:ECCV:2022:ZeroShotPose},
who estimate relative poses between different instances
using semantic correspondences from multiple RGB-D observations and target views, and
GSA~\cite{Amoyal:CVPR:2026:GSA},
which aligns 3D Gaussian Splatting models using
multi-view visual features.
In contrast, our method uses geometry-predicted
semantics to guide $\mathrm{SO}(3)$-equivariant
pooling, enabling correspondence-free
partial-to-partial cross-instance alignment
under arbitrary rotations, without
RGB, geometric overlap, or shared visible semantic parts.

\noindent\textbf{3D Canonicalization and Category-Level Pose Estimation.}
Category-level 6D pose estimation typically recovers
object-to-camera poses from RGB or RGB-D observations
~\cite{Wang:CVPR:2019:NOCS,Tian:ECCV:2020:SPD,
Lin:ICCV:2021:DualPoseNet,Fan:ECCV:2022:OLDNet,
Li:CVPR:2025:GCEPose,Zhang:ECCV:2024:Omni6DPose}.
Depth-based methods such as FS-Net, GPV-Pose, HS-Pose,
and SE3-Pose~\cite{Chen:CVPR:2021:FSNet,
Di:CVPR:2022:GPVPose,Zheng:CVPR:2023:HSPose,
Du:TIM:2025:SE3Pose} also process partial point clouds,
but generally assume known object categories and are
commonly evaluated on predominantly upright objects
(CAMERA25 and REAL275~\cite{Wang:CVPR:2019:NOCS}),
rather than under arbitrary $\mathrm{SO}(3)$ rotations.
Other works study geometric equivariance and point-cloud
canonicalization. Compass~\cite{Spezialetti:NeurIPS:2020:Compass},
Canonical Capsules~\cite{Sun:NeurIPS:2021:CanonicalCapsules},
SE(3)-eSCOPE~\cite{Li:NeurIPS:2021:EquiPose},
and shape-pose disentanglement with Vector Neurons
~\cite{Katzir:ECCV:2022:ShapePose} learn canonical orientations
through self-supervision, while EPN~\cite{Chen:CVPR:2021:EPN}
develops equivariant features for point-cloud alignment.
ConDor~\cite{Sajnani:CVPR:2022:ConDor} supports complete
and partial shapes but may predict reflections.
CHOIR~\cite{Kim:ICML:2023:CHOIR} combines equivariant
orientation prediction with invariant residual learning.
C3PO~\cite{Chi:3DV:2026:C3PO} canonicalizes partial
reconstructions using visual correspondences.
In contrast, our ground-truth-supervised formulation
jointly learns a shared canonical feature reference,
enabling category-agnostic canonicalization of partial
point clouds through closed-form alignment, without
category labels or a learned pose-regression head.


\noindent\textbf{Semantic 3D Representation Learning.}
OpenScene~\cite{peng2023openscene} transfers multi-view
image features to 3D for open-vocabulary scene understanding,
while Diff3F~\cite{dutt2024diff3f} extracts semantic features
on untextured 3D shapes.
Recent self-supervised point-cloud encoders, including
Sonata~\cite{Wu:CVPR:2025:Sonata},
Concerto~\cite{Zhang:NeurIPS:2025:Concerto}, and
Utonia~\cite{Zhang:ICML:2026:Utonia}, learn general-purpose
3D representations, with Utonia also encouraging
rotation invariance.
DinoComplete~\cite{Algan:NeurIPS:2026:DinoComplete} 
distills DINOv3 features from partial TSDF volumes
for shape completion, with canonically oriented inputs
providing an implicit orientation prior for
semantic prediction.
In contrast, we train a predictor on severely partial,
potentially disconnected point clouds under arbitrary
$\mathrm{SO}(3)$ rotations to recover approximately
rotation-invariant DINOv2-derived semantic descriptors
~\cite{Oquab:TMLR:2024:DINOv2}.
These semantic predictions guide the pooling of
equivariant geometric features.

\section{Method}
\label{sec:method}

\subsection{Method Overview}
\label{sec:method_overview}
\begin{figure*}[t!]
\centering
\definecolor{sgeG}{HTML}{1E6B23}  \definecolor{sgeGf}{HTML}{E8F1E8}
\definecolor{encB}{HTML}{1F5F85}  \definecolor{encBf}{HTML}{EAF6FB}
\definecolor{semP}{HTML}{7030A0}  \definecolor{semPf}{HTML}{FDF6FB}
\definecolor{canR}{HTML}{C00000}  \definecolor{canRf}{HTML}{F8E5E5}
\definecolor{inS}{HTML}{A9C4D0}   \definecolor{inSf}{HTML}{F7FAFD}
\definecolor{sepC}{HTML}{8C8C8C}
\resizebox{\textwidth}{!}{%
\begin{tikzpicture}[
    font=\small,
    >={Stealth[length=4pt,width=3.5pt]},
    blk/.style={draw=#1, fill=#1f, rounded corners=5pt, line width=0.9pt, align=center,
                font=\small\bfseries, text=#1},
    inbox/.style={draw=inS, fill=inSf, rounded corners=6pt, line width=0.7pt,
                  minimum width=1.8cm, minimum height=1.8cm},
    flow/.style={->, line width=0.6pt, draw=#1, rounded corners=1pt},
    lbl/.style={font=\scriptsize, inner sep=1.5pt},
    sep/.style={sepC, dashed, line width=0.7pt, dash pattern=on 4pt off 3pt},
    brace/.style={decorate, decoration={brace, amplitude=5pt, mirror, raise=0pt}, draw=encB, line width=0.8pt},
  ]

\newcommand{\flame}[2][0.28cm]{\node[anchor=south east, inner sep=1.5pt] at (#2.south east) {\includegraphics[height=#1]{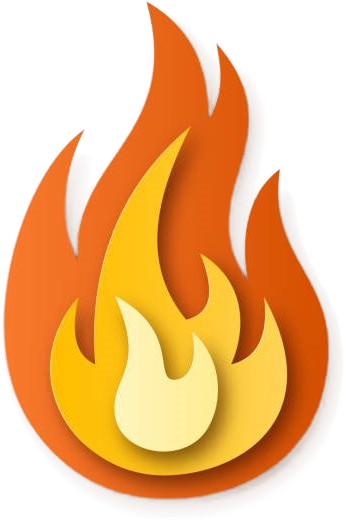}};}
\newcommand{\frozen}[1]{\node[anchor=south east, inner sep=2pt] at (#1.south east) {\includegraphics[height=0.26cm]{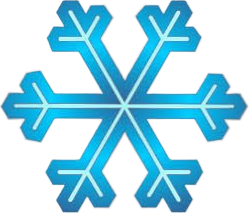}};}
\newcommand{\icon}[2]{\node[anchor=south west, inner sep=2pt] at (#1.south west) {\includegraphics[height=0.34cm]{figures/sge3/#2}};}
\newcommand{\solver}[2]{%
  \node[blk=encB, minimum width=2.15cm, minimum height=1.2cm] (#1) at #2
    {Closed-Form\\[-1pt]Rotation Solver\\[1pt]
     {\setlength{\fboxsep}{1pt}\fcolorbox{encB}{white}{\scriptsize Kabsch-Umeyama}}};}
\newcommand{\sge}[3]{%
  \node[blk=sgeG, minimum width=2.45cm, minimum height=1.0cm] (#1) at #2 {};
  \node[font=\small\bfseries, text=sgeG] at ($(#1.center)+(0.16,0.06)$) {SGE Encoder};
  \flame{#1}\icon{#1}{#3}}

\begin{scope}
  \node[inbox] (in) at (-0.55,2.2) {};
  \node[anchor=north, font=\small\bfseries, inner sep=2pt] at (in.north) {Input};
  \node at ($(in.center)+(0,0.03)$) {\includegraphics[width=1.3cm]{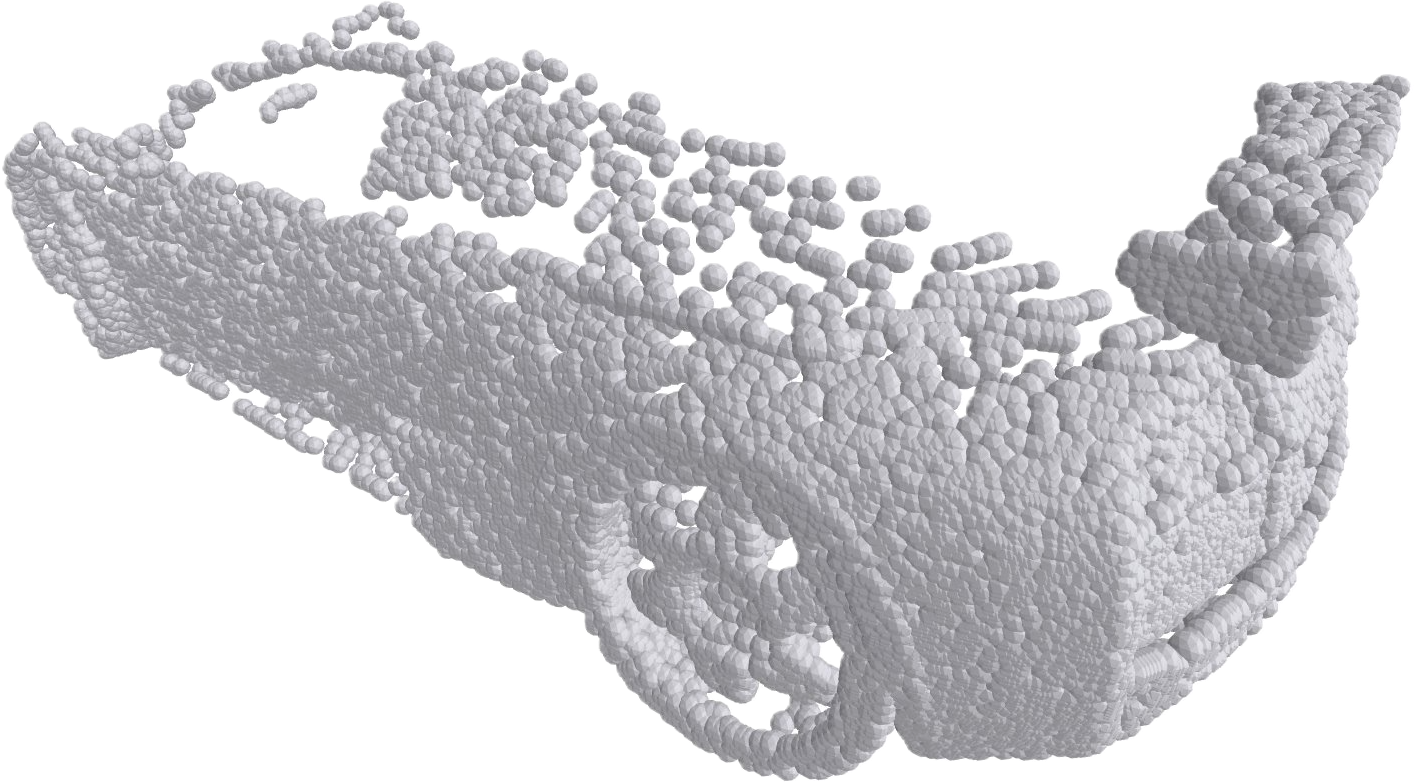}};
  \node[anchor=south, lbl] at (in.south) {$\mathbf{X}\in\mathbb{R}^{N\times 3}$};

  \node[blk=encB, minimum width=2.45cm, minimum height=0.95cm] (so3) at (2.45,3.55) {SO(3)-Equivariant\\[-1pt]Encoder};
  \flame{so3}
  \node[blk=semP, minimum width=2.45cm, minimum height=0.95cm] (sem) at (2.45,0.58) {3D Semantic\\[-1pt]Predictor};
  \frozen{sem}
  
  \node[blk=semP, minimum width=1.25cm, minimum height=0.7cm, font=\footnotesize\bfseries] (mlp) at (5.5,0.58) {Pooling\\[-2pt]MLP};
  \flame[0.22cm]{mlp}
  \node[blk=semP, minimum width=1.95cm, minimum height=1.6cm] (pool) at (5.5,2.2)
       {Semantically\\[-1pt]Guided\\[-1pt]Equivariant\\[-1pt]Pooling};
  \flame{pool}

  \draw[sgeG, dashed, line width=1pt, rounded corners=9pt, dash pattern=on 5pt off 3pt]
       (0.47,-0.05) rectangle (6.75,4.75);
  \node[font=\large\bfseries, text=sgeG] at (3.61,4.45) {SGE Encoder};

  \coordinate (split) at (0.68,2.2);
  \draw[flow=sgeG, -] (in.east) -- (split);
  \draw[flow=encB] (split) |- (so3.west);
  \draw[flow=semP] (split) |- (sem.west);
  \fill[sgeG] (split) circle (1.2pt);

  \draw[flow=encB] (so3.east) -| (pool.north);
  \draw[flow=semP] (sem.east) -- (mlp.west)
       node[pos=0.46, above=-1pt] {\includegraphics[width=1.0cm]{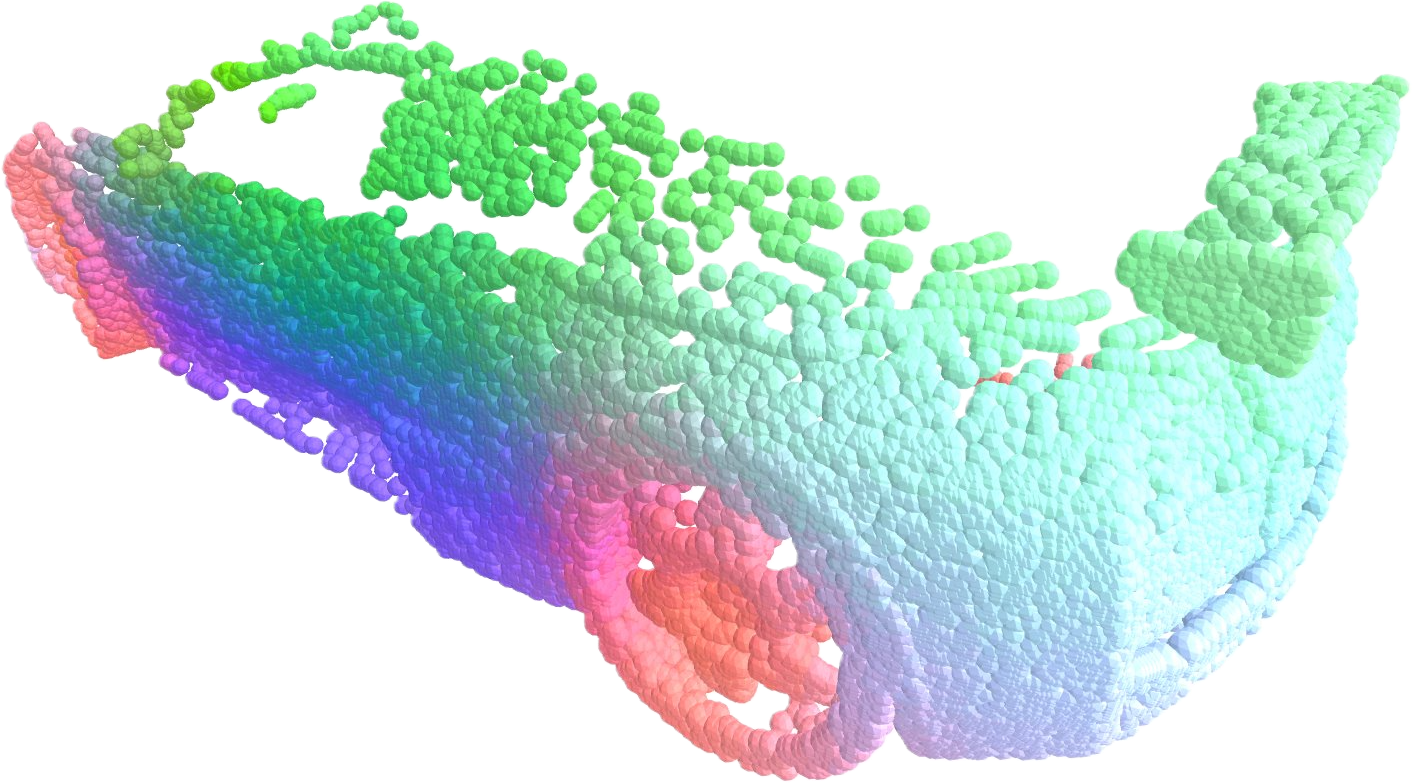}};
  \draw[flow=semP] (mlp.north) -- (pool.south);

  \draw[flow=sgeG] (pool.east) -- (7.15,2.2);
\end{scope}

\draw[sep] (7.45,-0.4) -- (7.45,4.9);

\begin{scope}[xshift=7.85cm]
  \node[inbox] (srcA) at (0.72,3.6) {};
  \node[anchor=north, font=\small\bfseries, inner sep=2pt] at (srcA.north) {Source};
  \node at ($(srcA.center)+(0,0.03)$) {\includegraphics[width=1.3cm]{figures/sge3/car_source.png}};
  \node[anchor=south, lbl] at (srcA.south) {$\mathbf{X}_A\in\mathbb{R}^{N\times 3}$};

  \node[inbox] (srcB) at (0.72,0.85) {};
  \node[anchor=north, font=\small\bfseries, inner sep=2pt] at (srcB.north) {Target};
  \node at ($(srcB.center)+(0,0.0)$) {\includegraphics[height=0.95cm]{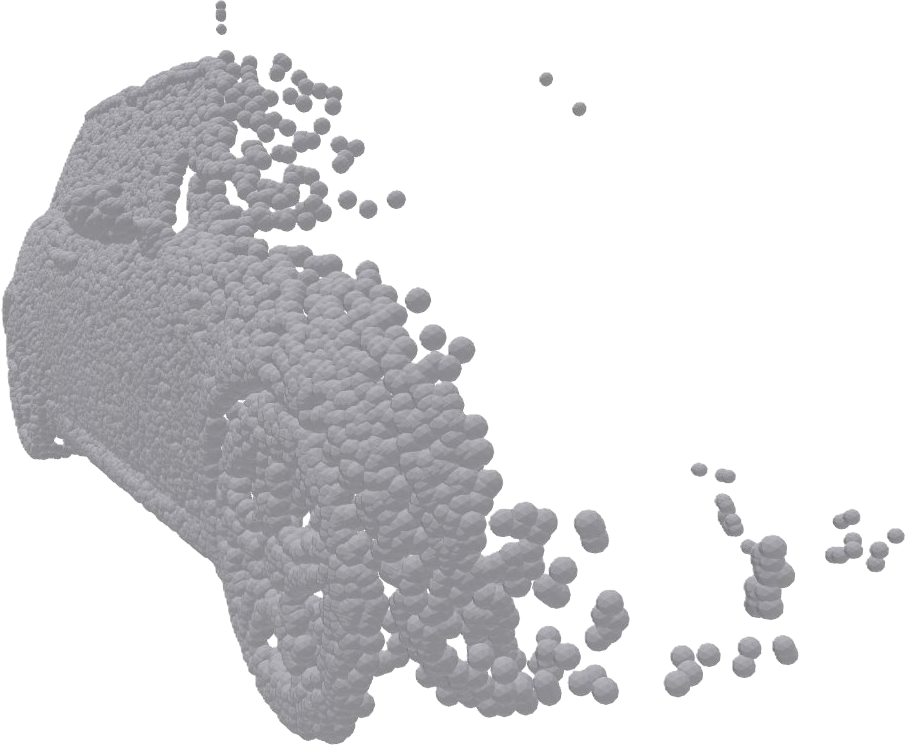}};
  \node[anchor=south, lbl] at (srcB.south) {$\mathbf{X}_B\in\mathbb{R}^{N\times 3}$};

  \sge{sgeA}{(3.1,3.6)}{car_semantic.png}
  \sge{sgeB}{(3.1,0.85)}{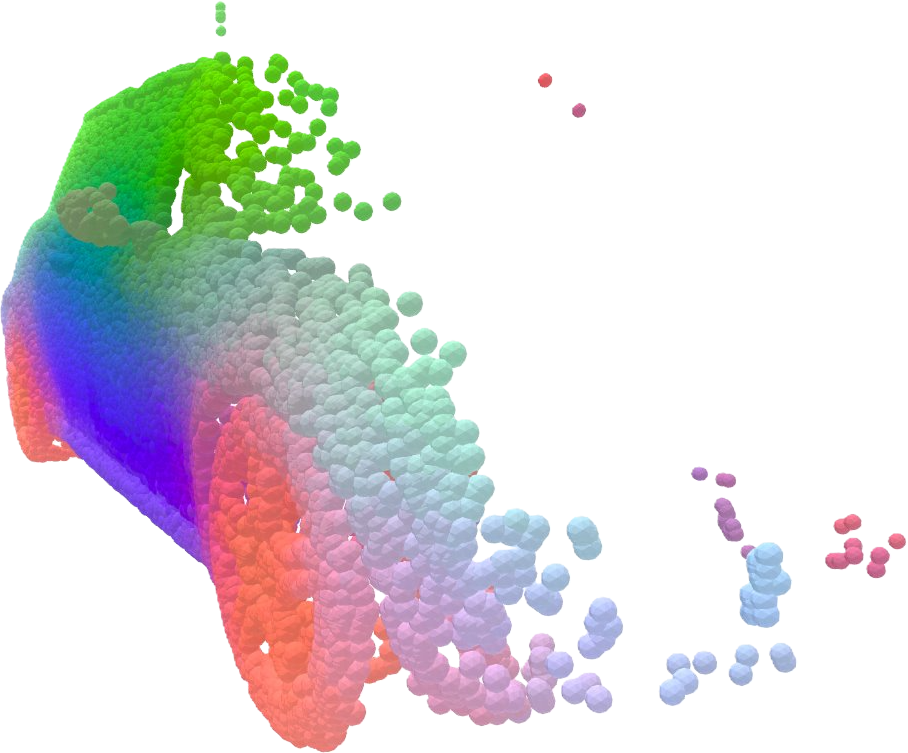}
  \draw[sgeG, dotted, line width=1.4pt] (sgeA.south) -- (sgeB.north)
       node[midway, left, font=\scriptsize, text=sgeG, align=right] {Shared\\[-2pt]Weights};

  \draw[flow=sgeG] (srcA.east) -- (sgeA.west);
  \draw[flow=sgeG] (srcB.east) -- (sgeB.west);

  \solver{solvP}{(4.95,2.22)}
  \draw[flow=sgeG] (sgeA.east) -| (solvP.north);
  \draw[flow=sgeG] (sgeB.east) -| (solvP.south);
  \draw[flow=encB] (solvP.east) -- ++(0.4,0);

  \node[anchor=south west] at (6.45,2.9) {\includegraphics[width=1.25cm]{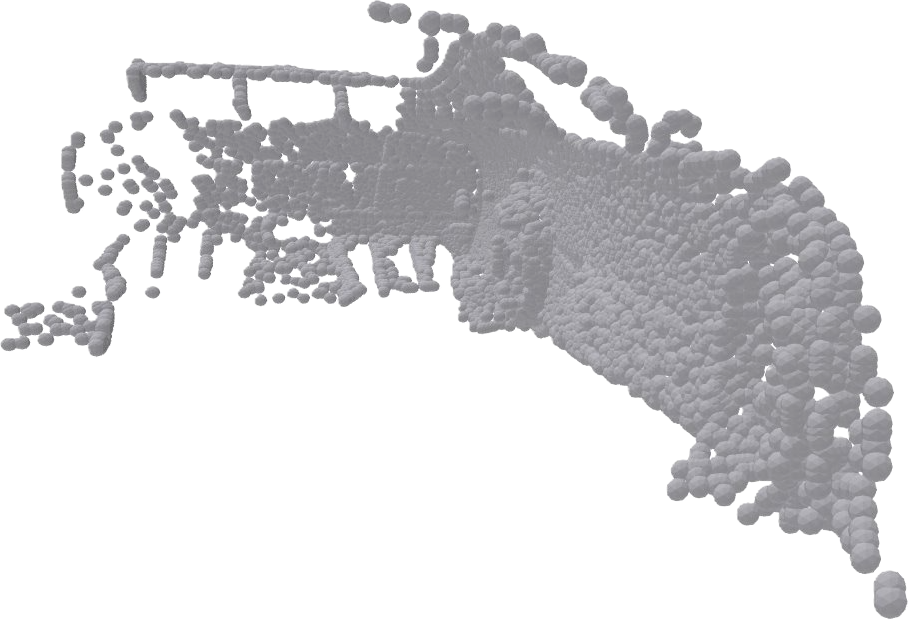}};
  \node[anchor=south west] at (8.0,2.95) {\includegraphics[width=1.25cm]{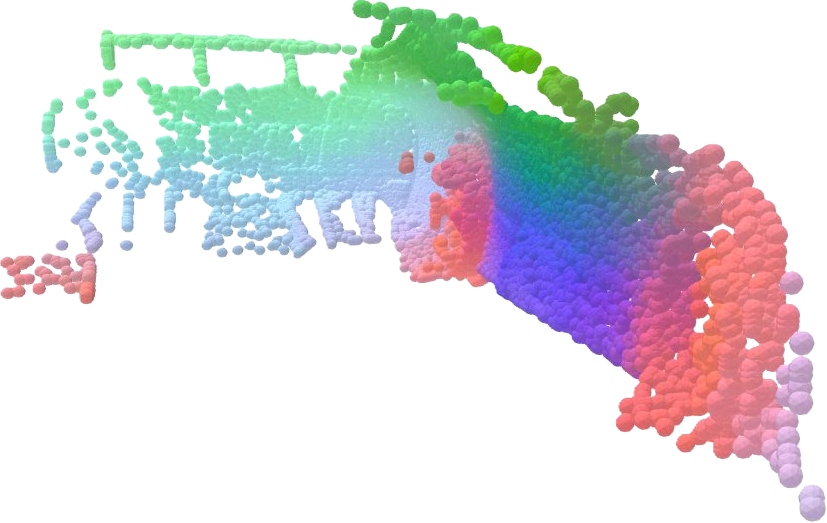}};
  \node[anchor=south west] at (6.45,1.6) {\includegraphics[width=1.2cm]{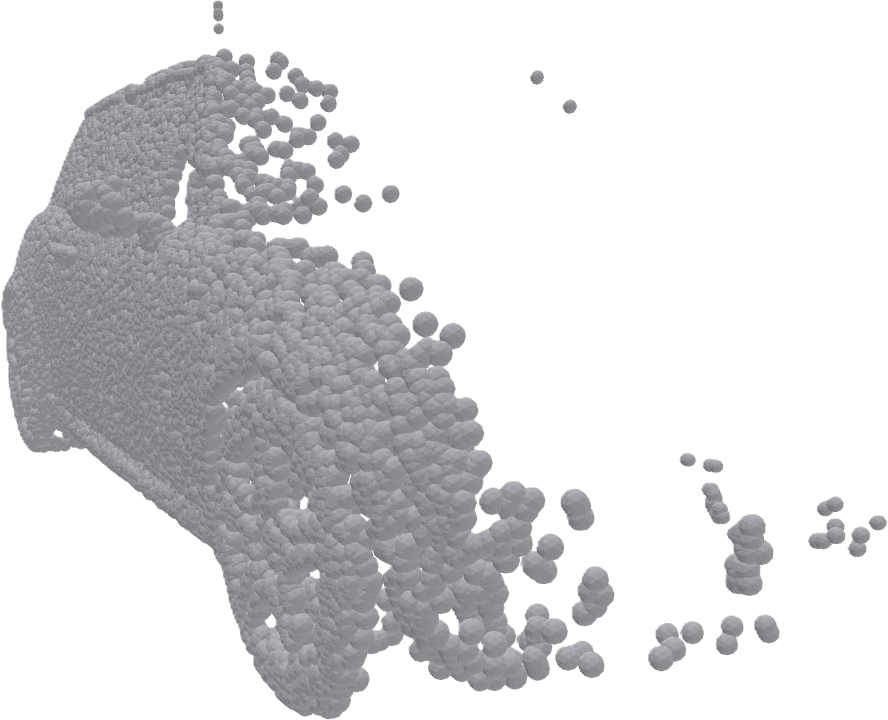}};
  \node[anchor=south west] at (8.0,1.55) {\includegraphics[width=1.2cm]{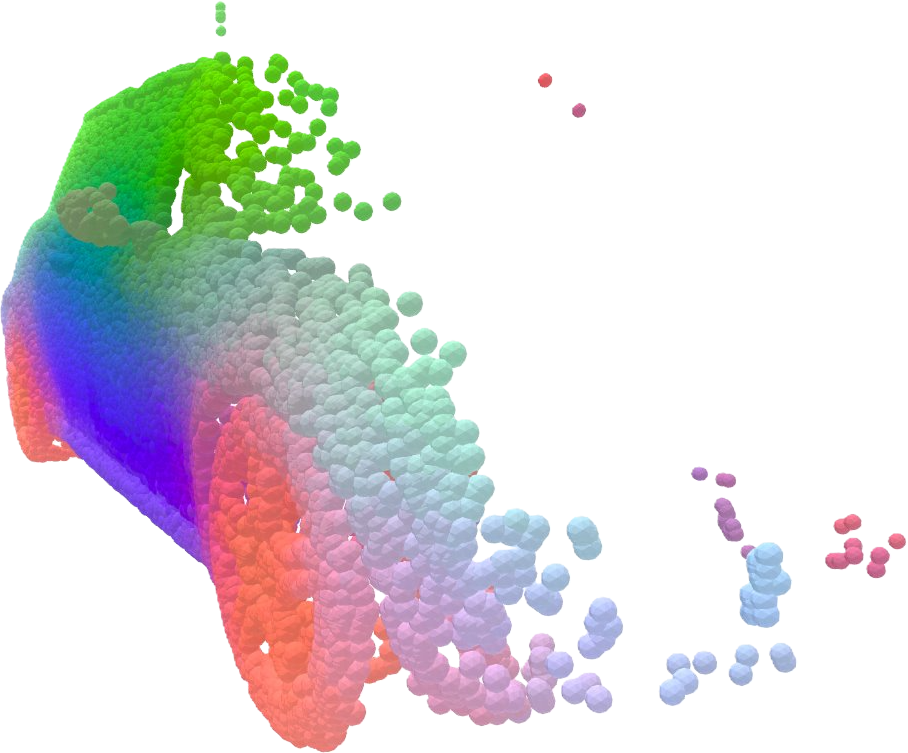}};
  \draw[brace] (6.45,1.4) -- (9.25,1.4);
  \node[anchor=east, font=\footnotesize\bfseries, align=center] (ovlT) at (7.55,0.4) {Overlay of\\[-1pt]Aligned Partial\\[-1pt]Observations};
  \draw[->, line width=0.6pt] ([xshift=2pt]ovlT.east) -- ++(0.45,0) coordinate (ovlA);
  \node[anchor=west, inner sep=1pt] (ovl) at ([xshift=1pt]ovlA) {\includegraphics[width=1.15cm]{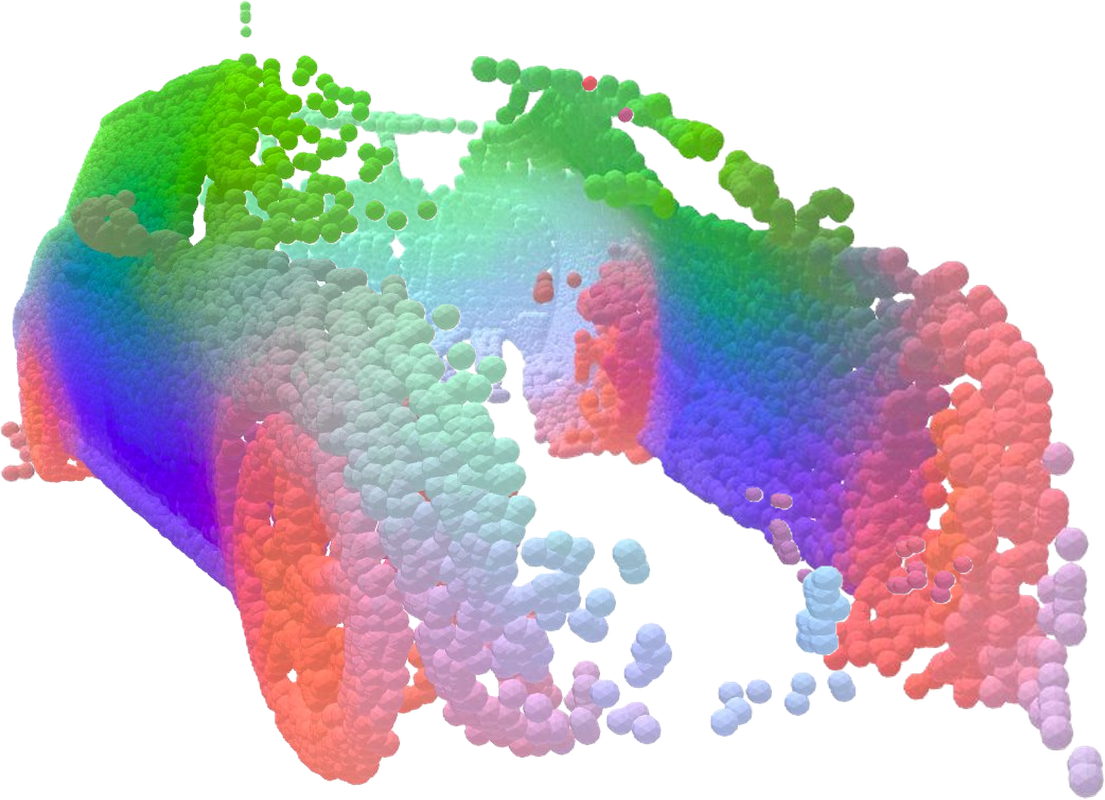}};
\end{scope}

\draw[sep] (17.4,-0.4) -- (17.4,4.9);

\begin{scope}[xshift=17.75cm]
  \node[inbox] (srcC) at (0.72,3.6) {};
  \node[anchor=north, font=\small\bfseries, inner sep=2pt] at (srcC.north) {Source};
  \node at ($(srcC.center)+(0,0.0)$) {\includegraphics[width=1.2cm]{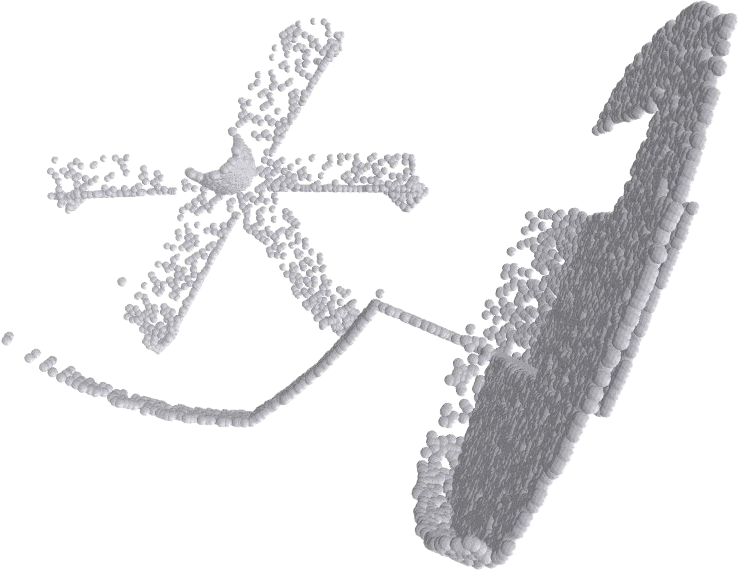}};
  \node[anchor=south, lbl] at (srcC.south) {$\mathbf{X}_A\in\mathbb{R}^{N\times 3}$};

  \sge{sgeC}{(3.1,3.6)}{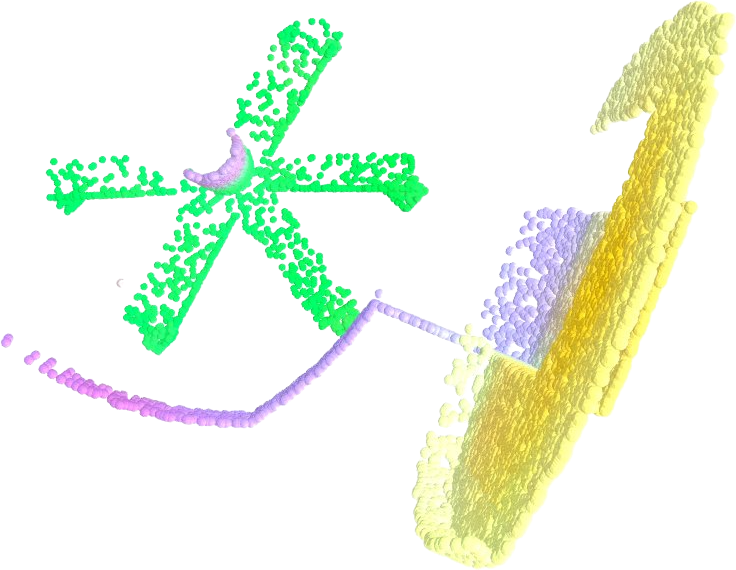}
  \draw[flow=sgeG] (srcC.east) -- (sgeC.west);

  \node[blk=canR, minimum width=2.75cm, minimum height=1.0cm] (fstar) at (2.95,0.85) {};
  \node[font=\footnotesize\bfseries, text=canR, align=center] at ($(fstar.center)+(-0.1,0.02)$)
       {$\boldsymbol{\mathbf{F}^{\star}}$: Learnable\\[-1pt]Canonical Features};
  \flame{fstar}

  \solver{solvC}{(4.95,2.22)}
  \draw[flow=sgeG] (sgeC.east) -| (solvC.north);
  \draw[flow=canR] (fstar.east) -| (solvC.south);
  \draw[flow=encB] (solvC.east) -- ++(0.4,0);

  \node[anchor=south west] at (6.5,1.6) {\includegraphics[height=2.45cm]{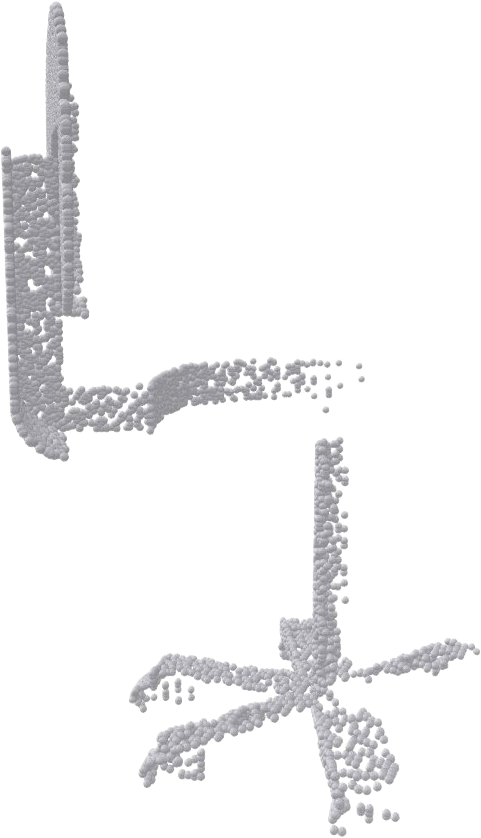}};
  \node[anchor=south west] at (7.85,1.6) {\includegraphics[height=2.45cm]{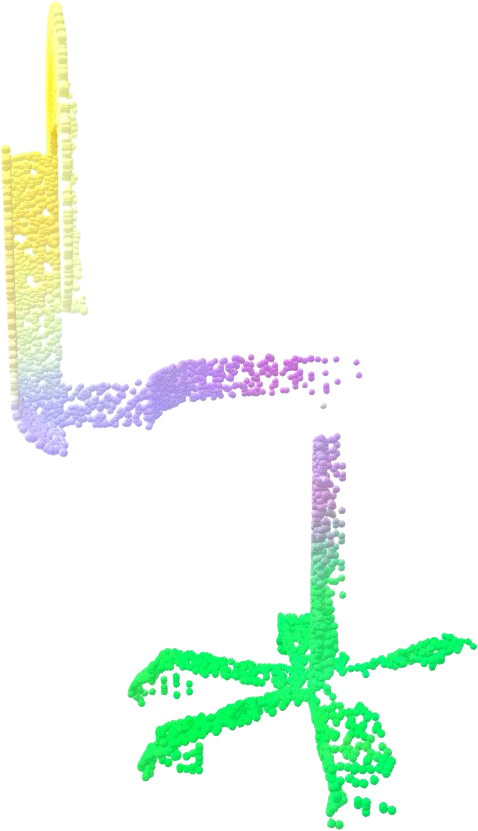}};
  \draw[brace] (6.45,1.4) -- (9.3,1.4);
  \node at (8.75,0.3) (ax) {\includegraphics[height=1.35cm]{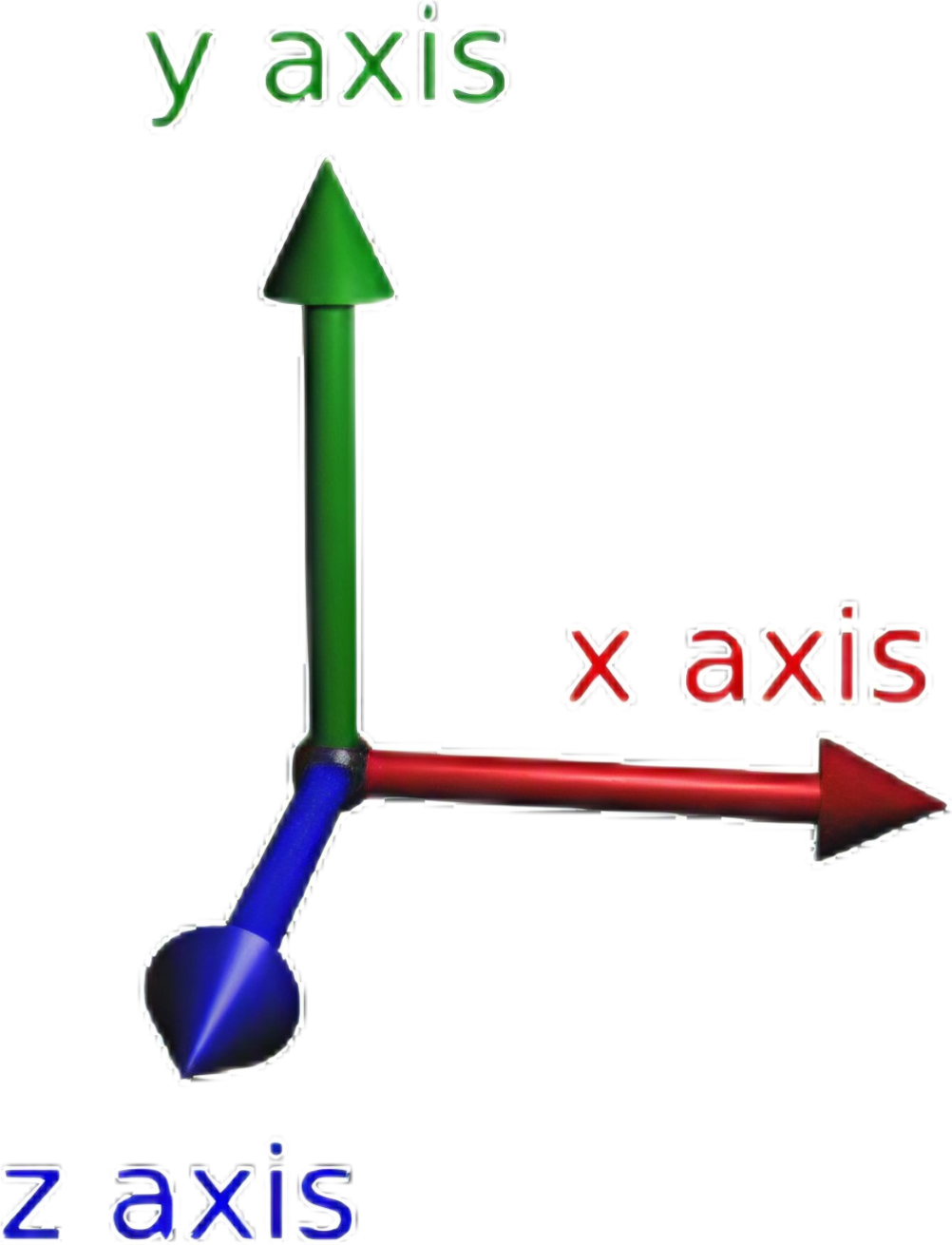}};
  \node[anchor=east, font=\footnotesize\bfseries, align=center] at (8.15,0.45)
       {Aligned Object\\[0pt]to the Canonical\\[0pt]Orientation Frame};
\end{scope}
\end{tikzpicture}%
}
\caption{
    \textbf{SGE encoder (left), pairwise (middle) and canonical (right) variants.}
    The SGE encoder pools per-point $\mathrm{SO}(3)$-equivariant features into a global equivariant representation, weighted by descriptors from a frozen 3D semantic predictor (\autoref{sec:method_pool}); a parameter-free closed-form solver aligns representations (\autoref{sec:method_rotation}).
    \emph{Pairwise}: $\mathbf{X}_A$ and $\mathbf{X}_B$ are encoded with shared weights, and the solver returns their relative rotation $\mathbf{R}_{AB}$.
    \emph{Canonical}: learnable canonical features $\mathbf{F}^{\star}$, shared across all objects and categories, replace the target, so a single forward pass returns the absolute pose of one object (\autoref{sec:method_variants}).
}
\label{fig:method_variants}\label{fig:pairwise_method}\label{fig:canon_method}
\vspace{-0.5cm}
\end{figure*}

Our framework combines semantic guidance with
$\mathrm{SO}(3)$-equivariant geometric representations
to align complete and partial point clouds of different
instances, within and across categories.
\FigureRef{fig:method_variants} illustrates the encoder and both formulations.
We begin by formalizing the pairwise alignment and
single-object canonicalization tasks (\autoref{sec:method_setup}).
We then infer approximately rotation-invariant semantic
descriptors directly from point-cloud geometry
(\autoref{sec:method_dino}), while an $\mathrm{SO}(3)$-equivariant
encoder extracts orientation-aware geometric features
(\autoref{sec:method_vn}).
The predicted semantics then guide the pooling of these
features into a global, approximately
$\mathrm{SO}(3)$-equivariant representation
(\autoref{sec:method_pool}).
Finally, rotations are recovered through closed-form Procrustes
alignment (\autoref{sec:method_rotation}), either directly between
two observations or against a jointly learned canonical feature
reference for independent canonicalization
(\autoref{sec:method_variants}).
Training is detailed in~\autoref{sec:method_training}.

\subsection{Problem Formulation}
\label{sec:method_setup}

We consider two settings for 3D rotation alignment:
\emph{pairwise} and \emph{canonical}.
The inputs are complete or partial point clouds consisting
of 3D coordinates and geometry-derived surface normals,
without RGB or texture information.
We do not require pointwise correspondences, overlapping
surface regions, or shared visible semantic parts.

Each observation is independently mean-centered and isotropically scaled by its 95th-percentile point-to-centroid distance, preserving $\mathrm{SO}(3)$ equivariance (see the appendix).

\noindent\textbf{Canonical reference frame.}
Alignment across instances and categories is defined relative
to predefined canonical orientations, which are consistent across categories.
Let $\mathbf{R}_A,\mathbf{R}_B\in\mathrm{SO}(3)$ denote the absolute
rotations of two observations relative to their
canonical orientations.

\noindent\textbf{Pairwise alignment.}
Given two point clouds
$\mathbf{X}_A\in\mathbb{R}^{N_A\times3}$ and
$\mathbf{X}_B\in\mathbb{R}^{N_B\times3}$
representing different object instances, our goal is
to directly estimate their relative rotation
$\mathbf{R}_{AB}\in\mathrm{SO}(3)$,
which maps the orientation of $\mathbf{X}_A$
to that of $\mathbf{X}_B$, where
$\mathbf{R}_{AB}=\mathbf{R}_B \mathbf{R}_A^\top$.

\noindent\textbf{Canonical alignment.}
Given a single point cloud
$\mathbf{X}\in\mathbb{R}^{N\times3}$,
our goal is to estimate its absolute rotation
$\mathbf{R}\in\mathrm{SO}(3)$
relative to the predefined canonical reference frame.
This allows each object to be canonicalized
independently, without a second observation; relative
rotations can also be recovered by composing individual estimates.

\begin{figure}[t!]
    \centering
    \definecolor{spP}{HTML}{7030A0}\definecolor{spPf}{HTML}{FDF6FB}
    \resizebox{\linewidth}{!}{%
    \begin{tikzpicture}[>={Stealth[length=4pt,width=3.5pt]}]
        \node[anchor=west, inner sep=0] (in) at (0,0.82) {\includegraphics[height=1.65cm]{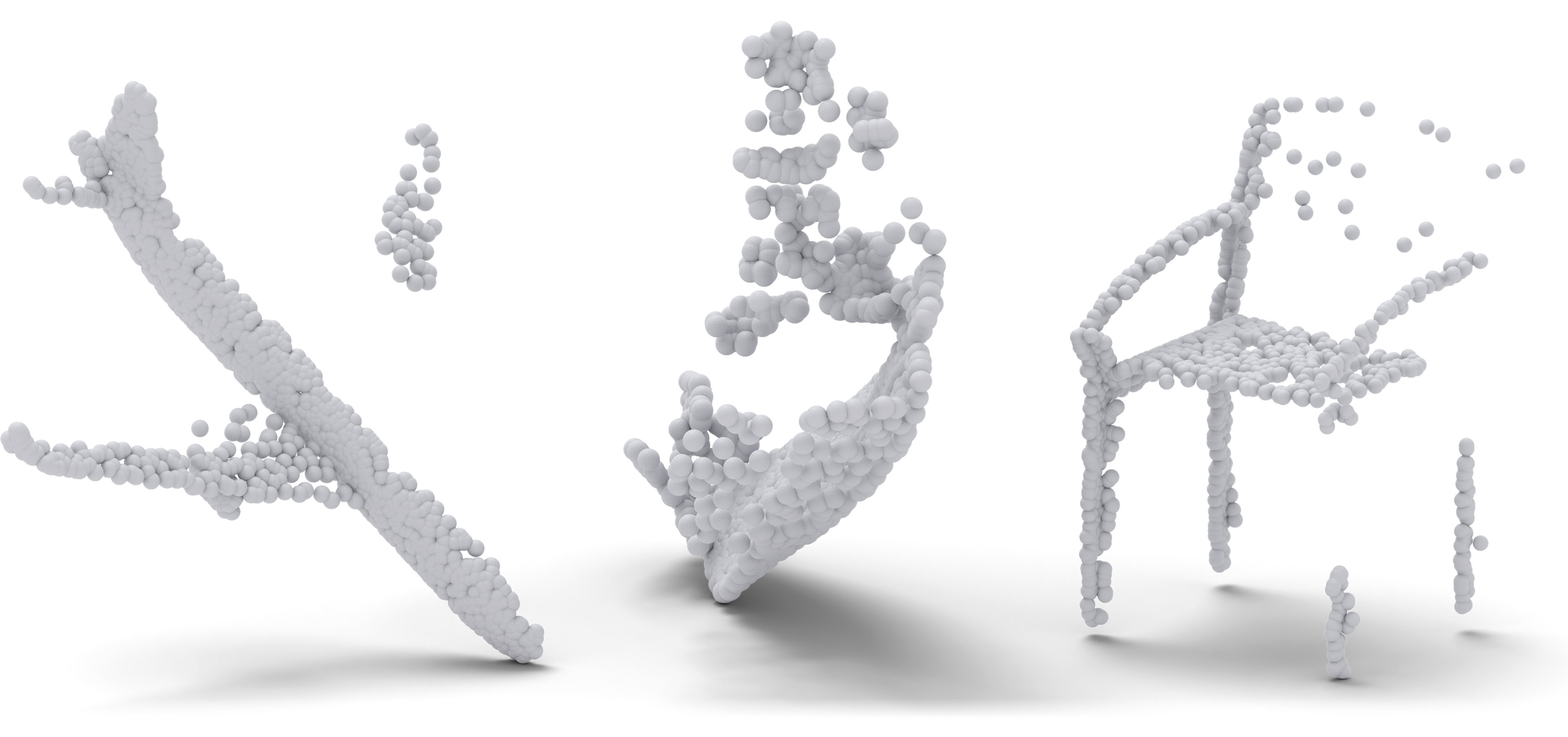}};

        \node[draw=spP, fill=spPf, rounded corners=5pt, line width=0.9pt,
              minimum width=2.3cm, minimum height=1.35cm, anchor=west] (sp) at ($(in.east)+(0.6,0)$) {};
        \node[text=spP, font=\small\bfseries, align=center] at ($(sp.center)+(0,0.19)$) {3D Semantic\\[-1pt]Predictor};
        \node[draw=spP, fill=white, rounded corners=1.5pt, text=spP, font=\scriptsize\bfseries,
              inner xsep=2.5pt, inner ysep=1pt] at ($(sp.center)+(0,-0.36)$) {PTv3};
        \node[anchor=south east, inner sep=1.5pt] at (sp.south east) {\includegraphics[height=0.28cm]{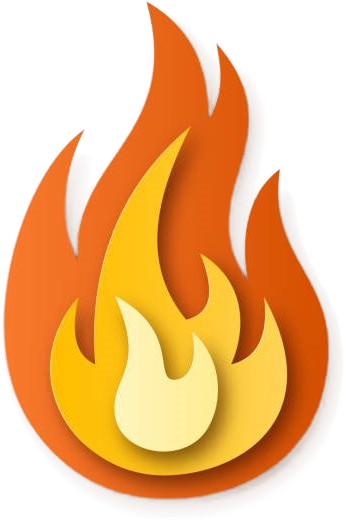}};

        \node[anchor=west, inner sep=0] (out) at ($(sp.east)+(0.6,0)$) {\includegraphics[height=1.65cm]{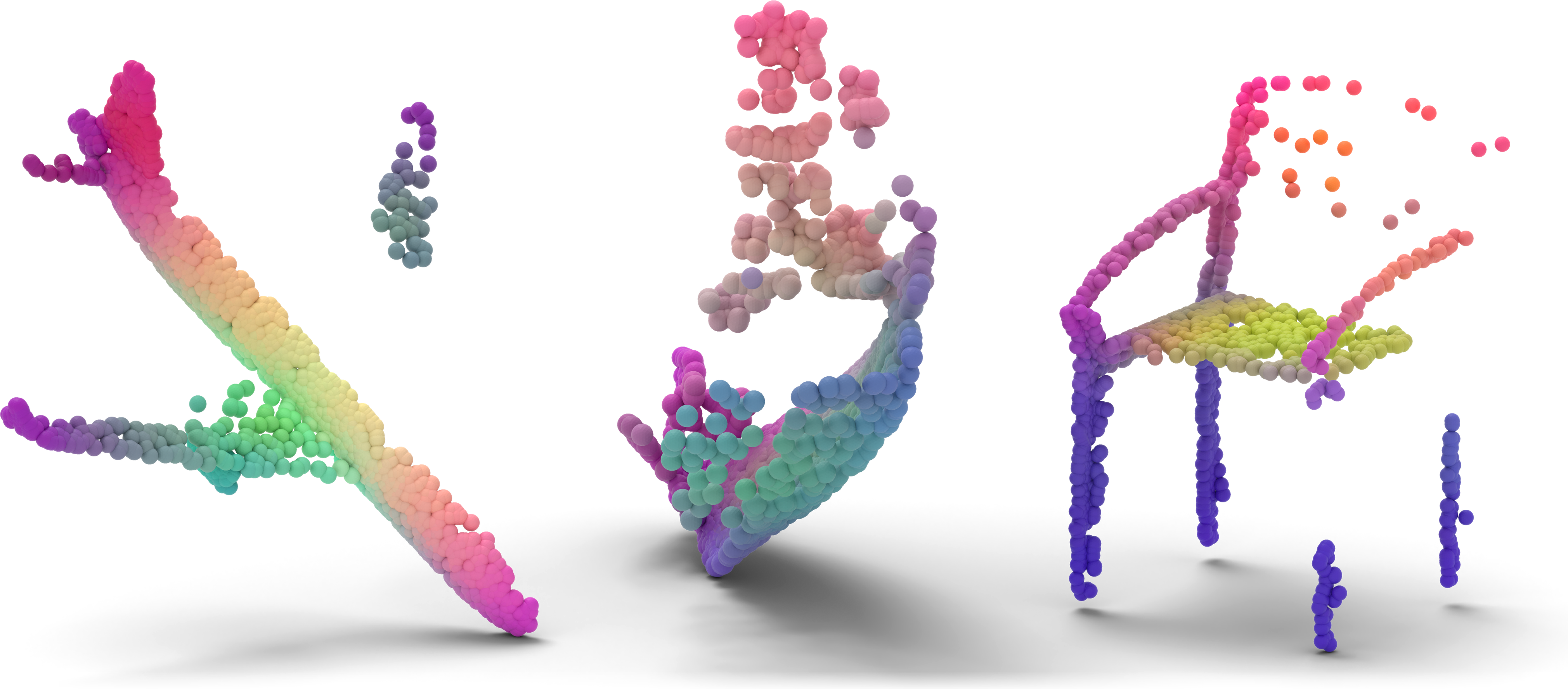}};

        \draw[->, line width=0.7pt] ($(in.east)+(0.1,0)$) -- (sp.west);
        \draw[->, line width=0.7pt] (sp.east) -- ($(out.west)+(-0.1,0)$);
    \end{tikzpicture}}

    \caption{
Given a partial point cloud with only 3D coordinates, our semantic predictor (Point Transformer V3~\cite{Wu:CVPR:2024:PTv3}) estimates a descriptor for each observed point.
    }
    \label{fig:partial_semantic_predictor}
\vspace{-0.4cm}
\end{figure}

\subsection{Semantic Prediction from Geometry}
\label{sec:method_dino}

We learn to predict a semantic descriptor for each observed
3D point directly from geometry.
Following prior work on transferring image features to
3D~\cite{peng2023openscene,dutt2024diff3f},
we render each training object from multiple viewpoints
and extract DINOv2~\cite{Oquab:TMLR:2024:DINOv2}
descriptors from the rendered images.
These descriptors are back-projected onto the corresponding
visible surface points and averaged across views,
yielding per-point targets $\mathbf{D}^{\mathrm{gt}}\in\mathbb{R}^{N\times d}$ ($d=1024$).
This aggregation reduces view-dependent variations arising
from patch discretization, occlusions, and image context.

A Point Transformer V3~\cite{Wu:CVPR:2024:PTv3} network $g_\phi$ is then trained to predict them from geometry, $\mathbf{D}(\mathbf{X})=g_\phi(\mathbf{X})\in\mathbb{R}^{N\times d}$ (\autoref{fig:partial_semantic_predictor}), with a cosine-similarity and regression objective,
\begin{equation}
\mathcal{L}_{\mathrm{sem}}
=
\frac{1}{N}
\sum_{i=1}^{N}
\Big[
1-\cos\big(\mathbf{D}_i,\mathbf{D}^{\mathrm{gt}}_i\big)
+
\lambda
\big\lVert
\mathbf{D}_i-\mathbf{D}^{\mathrm{gt}}_i
\big\rVert_2^2
\Big],
\label{eq:semantic_loss}
\end{equation}
where $\mathbf{D}_i=\mathbf{D}_i(\mathbf{X})$, $\cos(\cdot,\cdot)$ denotes the cosine similarity, and $\lambda$ weights the regression term.

Training uses random $\mathrm{SO}(3)$ rotations and a mixture of complete objects and partial depth observations, encouraging the predictor to associate descriptors with \emph{what} structures are observed rather than with their current orientation or visibility pattern. At inference time, neither images nor DINOv2 are required: $g_\phi$ predicts the semantic descriptors directly from the observed point cloud.

Importantly, Point Transformer V3 is not rotation-invariant by construction. Instead, random $\mathrm{SO}(3)$ augmentation encourages $\mathbf{D}$ to be insensitive to input orientation while preserving its semantic meaning. Thus, the semantic branch provides approximately rotation-invariant information about \emph{what} structure each point represents.

\subsection{SO(3)-Equivariant Geometric Encoder}
\label{sec:method_vn}

In parallel, 
we feed the same point cloud to an
$\mathrm{SO}(3)$-equivariant geometric encoder based on Vector Neurons
(VN)~\cite{Deng:ICCV:2021:VNN}, following the encoder design of
EquivReg~\cite{Zhu:CoRL:2022:EquivReg}. Whereas EquivReg obtains its global
equivariant representation by mean pooling the local VN features, we retain the
per-point vector representations and aggregate them using our semantically guided
pooling (\autoref{sec:method_pool}). The encoder produces
$\mathbf{V}(\mathbf{X})=f_\theta(\mathbf{X})\in\mathbb{R}^{N\times C\times 3}$, where
$\mathbf{V}_{i,c}(\mathbf{X})\in\mathbb{R}^{3}$ denotes vector channel $c\in\{1,\ldots,C\}$ at point $i$.

The defining property of this representation is $\mathrm{SO}(3)$ equivariance.
With points in $\mathbf{X}$ stored as row vectors, a rotation
$\mathbf{R}\in\mathrm{SO}(3)$ acts as $\mathbf{X}\mathbf{R}^\top$, and the encoder satisfies
\begin{equation}
f_\theta(\mathbf{X}\mathbf{R}^\top)
=
f_\theta(\mathbf{X})\mathbf{R}^\top,
\label{eq:equivariance}
\end{equation}
where $\mathbf{R}^\top$ acts on the final three-dimensional axis of $\mathbf{V}$.

\noindent\textbf{Normals as an additional equivariant channel.}
Beyond the EquivReg~\cite{Zhu:CoRL:2022:EquivReg} VNN encoding, we augment the geometric input with
surface normals as an additional equivariant cue.
Normals are estimated from local point neighborhoods,
oriented relative to the observation centroid, and
concatenated with the coordinates as a second
$\mathrm{SO}(3)$-equivariant vector channel.
Implementation details are provided in the appendix,
with an ablation in~\autoref{sec:ablation}.

\subsection{Semantically Guided Equivariant Pooling}
\label{sec:method_pool}

The semantic and geometric branches provide complementary information. The semantic descriptors $\mathbf{D}$ indicate \emph{what} structure is observed, while the VN representation $\mathbf{V}$ retains \emph{how} that structure is oriented. We introduce \emph{semantically guided equivariant pooling} to combine them, using semantics to determine which local geometric structures contribute to the global orientation representation.

In contrast, EquivReg~\cite{Zhu:CoRL:2022:EquivReg} uses mean pooling, treating all points equally. This
is limiting for cross-instance partial observations, where different
visible structures give different orientation cues. Our pooling
instead weights points by their semantics in each channel, preserving equivariance.
A single shared MLP $h_\psi$ is applied independently to every point, mapping each semantic descriptor $\mathbf{D}_i(\mathbf{X})\in\mathbb{R}^{d}$ to a vector of $C$ non-negative weights, one per vector channel,
\begin{equation}
\mathbf{w}_i(\mathbf{X})
=
\operatorname{softplus}
\!\left(
h_\psi(\mathbf{D}_i(\mathbf{X}))
\right)
\in
\mathbb{R}_{\ge0}^{C}.
\end{equation}
Each channel's weights are normalized over all points,
\begin{equation}
\bar{\mathbf{w}}_{i,c}(\mathbf{X})
=
\frac{
\mathbf{w}_{i,c}(\mathbf{X})
}{
\sum_{j=1}^{N}
\mathbf{w}_{j,c}(\mathbf{X})
}.
\end{equation}
That is, for each channel $c$ separately, the normalized weights satisfy
$\sum_{i=1}^{N}\bar{\mathbf{w}}_{i,c}(\mathbf{X})=1$,
yielding an attention distribution over which points drive that channel. The resulting global vector for channel $c$ is
\begin{equation}
\mathbf{F}_{c}(\mathbf{X})
=
\sum_{i=1}^{N}
\bar{\mathbf{w}}_{i,c}(\mathbf{X})
\mathbf{V}_{i,c}(\mathbf{X})
\in
\mathbb{R}^{3}.
\label{eq:pool}
\end{equation}
Stacking the $C$ channel vectors as rows gives the global representation $\mathbf{F}(\mathbf{X})\in\mathbb{R}^{C\times3}$.

The key property of this construction is that scalar weighting preserves the equivariant transformation of the VN representation, provided that the weights are rotation-invariant. Specifically, suppose $\bar{\mathbf{w}}_{i,c}(\mathbf{X}\mathbf{R}^\top)=\bar{\mathbf{w}}_{i,c}(\mathbf{X})$, while the VN representation satisfies the exact equivariance relation $\mathbf{V}_{i,c}(\mathbf{X}\mathbf{R}^\top)=\mathbf{V}_{i,c}(\mathbf{X})\mathbf{R}^\top$.
Applying the pooling operation to the rotated input then gives
\begin{align}
\mathbf{F}_{c}(\mathbf{X}\mathbf{R}^\top)
&=
\sum_i
\bar{\mathbf{w}}_{i,c}(\mathbf{X}\mathbf{R}^\top)
\mathbf{V}_{i,c}(\mathbf{X}\mathbf{R}^\top)
\nonumber\\
&=
\Big(
\sum_i
\bar{\mathbf{w}}_{i,c}(\mathbf{X})
\mathbf{V}_{i,c}(\mathbf{X})
\Big)
\mathbf{R}^\top
=
\mathbf{F}_{c}(\mathbf{X})\mathbf{R}^\top.
\label{eq:pool_equivariance}
\end{align}
The second equality uses the invariance of the weights and the equivariance of the VN vectors; the shared rotation $\mathbf{R}^\top$ then factors out of the sum, leaving pooled representation of~\autoref{eq:pool}. Hence, under rotation-invariant semantic weights, the pooling operator preserves $\mathrm{SO}(3)$ equivariance.

In practice, Point Transformer V3 does not guarantee rotation-invariant semantic descriptors. Instead, the random $\mathrm{SO}(3)$ augmentation used to train the semantic predictor encourages $\mathbf{D}_i(\mathbf{X}\mathbf{R}^\top)\approx\mathbf{D}_i(\mathbf{X})$.
Since the same shared weighting function $h_\psi$ is applied point-wise to these descriptors, this gives
$\mathbf{w}_i(\mathbf{X}\mathbf{R}^\top)\approx\mathbf{w}_i(\mathbf{X})$ and, after the same per-channel normalization,
$\bar{\mathbf{w}}_{i,c}(\mathbf{X}\mathbf{R}^\top)\approx\bar{\mathbf{w}}_{i,c}(\mathbf{X})$, and consequently
\begin{equation}
\mathbf{F}_{c}(\mathbf{X}\mathbf{R}^\top)
\approx
\mathbf{F}_{c}(\mathbf{X})\mathbf{R}^\top.
\end{equation}

Semantics therefore determine \emph{what} geometric structures contribute to the global representation, while the VN vectors retain \emph{how} these structures are oriented. While the pooling construction preserves approximate rotation equivariance for a given input, consistency across instances, categories, and partial observations is learned through training. Together, these properties yield a semantically guided, approximately equivariant global representation $\mathbf{F}(\mathbf{X})$ for cross-instance and cross-category rotation alignment.

\subsection{Rotation Recovery via Feature Alignment}
\label{sec:method_rotation}

Given two global equivariant representations
$\mathbf{F}_A,\mathbf{F}_B\in\mathbb{R}^{C\times3}$,
we recover their relative rotation by solving the orthogonal Procrustes problem
\begin{equation}
\mathcal{P}(\mathbf{F}_A,\mathbf{F}_B)
=
\arg\min_{\mathbf{R}\in \mathrm{SO}(3)}
\left\|
\mathbf{F}_A \mathbf{R}^\top-\mathbf{F}_B
\right\|_F^2.
\label{eq:procrustes}
\end{equation}
We use the standard differentiable closed-form Kabsch--Umeyama solution~\cite{Umeyama:TPAMI:1991}, following the feature-space alignment formulation of EquivReg~\cite{Zhu:CoRL:2022:EquivReg}. Thus, rotation is recovered directly from the learned global representations without explicit point correspondences, iterative optimization, or an additional pose-regression head. 

\subsection{Pairwise and Canonical Formulations}
\label{sec:method_variants}

Both formulations share the same semantic predictor,
VN encoder, and semantically guided pooling, but differ
in the reference used for rotation recovery.

\noindent\textbf{Pairwise formulation.}
Given $\mathbf{X}_A$ and $\mathbf{X}_B$, their relative rotation is obtained by aligning their global representations:
\vspace{-4pt}
\begin{equation}
\mathbf{R}_{AB}
=
\mathcal{P}\left(
\mathbf{F}(\mathbf{X}_A),
\mathbf{F}(\mathbf{X}_B)
\right).
\label{eq:pairwise_rotation}
\end{equation}

\vspace{-4pt}
\noindent\textbf{Canonical formulation.}
We introduce a learnable canonical reference
$\mathbf{F}^{\star}\in\mathbb{R}^{C\times3}$,
shared across all training instances and categories.
Unlike the observation-dependent representations,
$\mathbf{F}^{\star}$ is directly optimized as a learnable
parameter, jointly with the feature encoder.
Supervision from ground-truth absolute rotations anchors
this reference to the dataset's canonical orientation,
providing a shared alignment target in feature space.
Each observation is independently aligned to this reference:
\vspace{-4pt}
\begin{equation}
\mathbf{R}_A
=
\mathcal{P}\left(
\mathbf{F}^{\star},
\mathbf{F}(\mathbf{X}_A)
\right).
\label{eq:canonical_rotation}
\end{equation}

For two observations, their relative rotation follows
by composition: $\mathbf{R}_{AB}=\mathbf{R}_B\mathbf{R}_A^\top$.

\subsection{Training}
\label{sec:method_training}

We first train the semantic predictor $g_\phi$ using
\autoref{eq:semantic_loss} and freeze it thereafter.
We then jointly optimize the VN encoder $f_\theta$ and
semantic-weighting network $h_\psi$, together with the
learnable canonical reference $\mathbf{F}^{\star}$
for canonicalization.
Both formulations use geodesic rotation supervision:
relative rotations for pairwise alignment and absolute
rotations for canonicalization.
Separate category-agnostic models are trained for complete
and partial observations, with additional mixed-category
pairwise training for cross-category alignment.
Implementation details, including ambiguity-aware
loss truncation, are given in the appendix.
\section{Experiments}
\label{sec:experiments}
We evaluate pairwise cross-instance alignment and single-object
canonicalization on complete objects (\autoref{sec:exp_full}),
partial observations (\autoref{sec:exp_partial}), and across
semantic categories (\autoref{sec:exp_crosscat}).
We further assess zero-shot transfer to real scans
(\autoref{sec:exp_omni}), compare canonicalization consistency
with ConDor (\autoref{sec:exp_condor}), and ablate semantic guidance (\autoref{sec:ablation}).

\subsection{Experimental Setup}
\label{sec:exp_setup}

\noindent\textbf{Datasets.}
We use ShapeNetCore~\cite{chang:Arxiv:2015:Shapenet},
retaining 11 rigid categories (see appendix).
Since our task requires a unique $SO(3)$ rotation
from geometry alone, we exclude geometrically ambiguous
categories and instances with inconsistent canonical
orientations (rotational symmetry or incorrect alignment),
identified by manual inspection before training and
independently of any model. The train/validation/test
splits contain 10{,}449/1{,}384/2{,}076 objects.
For real-world evaluation, we use 170 OmniObject3D
scans~\cite{Wu:CVPR:2023:OmniObject3D} from seven shared
categories, with the same filtering.

\noindent\textbf{Evaluation protocol.}
For \emph{pairwise registration}, our fixed test sets comprise
10{,}380 pairs of different object instances from the same
category and 5{,}500 cross-category pairs spanning all 55
category combinations. Each object is independently rotated.
For \emph{canonicalization}, each endpoint of the same-category
test pairs is evaluated independently against its ground-truth
absolute orientation, yielding 20{,}760 single-object observations.
We consider complete geometry and single-view depth observations.
For the latter, each object is rendered from a random
camera (field of view $45^\circ$--$70^\circ$), with 2{,}048
visible points. All methods are evaluated on
identical observations, rotations, and viewpoints.

\noindent\textbf{Baselines.}
Pairwise methods comprise FGR~\cite{zhou:ECCV:2016:FGR},
REGTR~\cite{yew:CVPR:2022:regtr},
RAP~\cite{Pan:ECCV:2026:RAP},
BUFFER-X~\cite{Seo:ICCV:2025:BUFFERX}, and
EquivReg~\cite{Zhu:CoRL:2022:EquivReg}.
RAP~\cite{Pan:ECCV:2026:RAP} targets general-purpose point
cloud registration, trained on over 100K samples from 17 diverse
datasets spanning objects, indoor, and outdoor scenes.
We evaluate whether its demonstrated zero-shot generalization
extends to cross-instance alignment, using its released
pretrained model since training code is not publicly available.
BUFFER-X~\cite{Seo:ICCV:2025:BUFFERX} relies on geometric
correspondences for training and registration, which are not
available across different instances. We therefore evaluate
its released 3DMatch-trained model, originally used to
demonstrate zero-shot generalization across diverse datasets,
on our benchmark.
EquivReg \cite{Zhu:CoRL:2022:EquivReg}, on which our equivariant feature-alignment formulation builds,
was originally evaluated on observations of the \emph{same} object.
We retrain it on our cross-instance data in both regimes, isolating
the benefit of semantic guidance over global mean pooling.

For single-object canonicalization, we compare with
CHOIR~\cite{Kim:ICML:2023:CHOIR},
SE(3)-eSCOPE~\cite{Li:NeurIPS:2021:EquiPose},
HS-Pose~\cite{Zheng:CVPR:2023:HSPose}, and
SE3-Pose~\cite{Du:TIM:2025:SE3Pose}, all trained on our data.
Following their respective category-aware formulations, CHOIR and
SE(3)-eSCOPE use separate per-category models, while HS-Pose and
SE3-Pose use their prescribed category-label inputs. In contrast,
ours uses one category-agnostic model per observation regime.
We assess ConDor~\cite{Sajnani:CVPR:2022:ConDor} separately as
its $O(3)$ frames need not produce valid $SO(3)$ relative rotations.

\noindent\textbf{Metrics.}
We measure pairwise registration by geodesic relative rotation
error (RRE) and canonicalization by geodesic absolute pose error.
We report the \emph{macro median} (mean of category-wise medians)
and \emph{Macro Acc@15$^\circ$} (mean of category-wise accuracies).
Since random partial views may be intrinsically ambiguous,
the median reduces sensitivity to extreme errors, while
Acc@15$^\circ$ captures the fraction of accurate predictions.
Cross-category relative rotations are estimated directly or
composed from canonical poses. CHOIR and SE(3)-eSCOPE require
per-category frame calibration on held-out data,
whereas ours does not.

\subsection{Full-Object Cross-Instance Alignment}
\label{sec:exp_full}

\begin{table}[t]
\renewcommand{\arraystretch}{0.88}
\captionsetup{font=footnotesize, skip=3pt}
\centering
\caption{
\textbf{Cross-instance rotation estimation on ShapeNet}, macro over 11 categories (per-category results in the appendix).
Med.: median ($^\circ$); @5, @15: accuracy within $5^\circ$, $15^\circ$ (\%). Best per group in \textbf{bold}.
$^\dagger$One model per category, calibrated on held-out data.
$^{\diamond}$Requires the ground-truth category label.
}
\label{tab:main_results}
\resizebox{\columnwidth}{!}{
\begin{tabular}{l ccc|ccc}
\toprule
 & \multicolumn{3}{c|}{Complete objects} & \multicolumn{3}{c}{Partial observations} \\
Method & Med.\,$\downarrow$ & @5\,$\uparrow$ & @15\,$\uparrow$ & Med.\,$\downarrow$ & @5\,$\uparrow$ & @15\,$\uparrow$ \\
\midrule
\multicolumn{7}{l}{\makebox[0pt][l]{\emph{(a) Pairwise registration: relative rotation error}}} \\
FGR~\cite{zhou:ECCV:2016:FGR} & 141.2 & 1.3 & 6.4 & 135.7 & 0.4 & 2.3 \\
REGTR~\cite{yew:CVPR:2022:regtr} & 149.6 & 1.4 & 5.0 & 147.5 & 1.1 & 4.4 \\
RAP~\cite{Pan:ECCV:2026:RAP} & 125.9 & 4.5 & 12.5 & 143.1 & 0.5 & 3.9 \\
BUFFER-X~\cite{Seo:ICCV:2025:BUFFERX} & 127.5 & 2.5 & 8.8 & 135.1 & 2.0 & 5.0 \\
EquivReg~\cite{Zhu:CoRL:2022:EquivReg} & 5.7 & 49.4 & 80.3 & 123.5 & 0.0 & 0.7 \\
Ours, pairwise & \textbf{2.2} & \textbf{80.0} & \textbf{91.6} & \textbf{8.2} & \textbf{44.3} & \textbf{70.4} \\
\midrule
\multicolumn{7}{l}{\makebox[0pt][l]{\emph{(b) Canonicalization: absolute pose error}}} \\
CHOIR$^\dagger$~\cite{Kim:ICML:2023:CHOIR} & 8.2 & 36.9 & 76.6 & 45.0 & 8.1 & 33.9 \\
SE(3)-eSCOPE$^\dagger$~\cite{Li:NeurIPS:2021:EquiPose} & 7.5 & 57.7 & 76.1 & 60.4 & 36.0 & 50.1 \\
HS-Pose$^{\diamond}$~\cite{Zheng:CVPR:2023:HSPose} & 9.2 & 19.0 & 75.1 & 57.7 & 0.8 & 11.9 \\
SE3-Pose$^{\diamond}$~\cite{Du:TIM:2025:SE3Pose} & 7.1 & 35.0 & 78.5 & 25.4 & 8.7 & 40.1 \\
Ours, canonical & \textbf{1.2} & \textbf{89.8} & \textbf{95.1} & \textbf{3.4} & \textbf{66.3} & \textbf{82.9} \\
\bottomrule
\end{tabular}
}
\vspace{-0.5cm}
\end{table}

We begin with complete shapes to isolate the challenge of
\emph{cross-instance variation} from that of missing geometry.
Although every pair consists of different objects, full observations
provide sufficient geometric context to establish consistent global
orientation. This contrast is evident in~\autoref{tab:main_results}(a):
correspondence-based and conventional registration methods perform
poorly, whereas EquivReg achieves $5.7^\circ$ macro median RRE.
Our pairwise variant further reduces this error to $2.2^\circ$
and improves macro Acc@15$^\circ$ from $80.3\%$ to $91.6\%$.
Thus, equivariant global representations already provide useful
orientation cues on complete objects, with semantic guidance
mainly raising Acc@15$^\circ$.

The canonical variant estimates each object's absolute orientation
without a second observation. It obtains $1.2^\circ$ macro median
error and $95.1\%$ Acc@15$^\circ$, compared with $7.1^\circ$ for
the strongest canonicalization baseline by macro median
(\autoref{tab:main_results}(b)). It achieves the lowest median in all
eleven categories (see the appendix) using a single category-agnostic model and without
a category-specific frame correction. Strong full-object
results alone, however, do not establish robustness to partiality: removing
visible structures changes the information available for estimating
a common orientation, as tested next. 


\subsection{Partial-to-Partial Cross-Instance Alignment}
\label{sec:exp_partial}

We next evaluate different instances of the same category, each
observed from an independent depth viewpoint.
Despite its strong full-object performance, EquivReg deteriorates
from $5.7^\circ$ to $123.5^\circ$ macro median RRE, with
Acc@15$^\circ$ dropping from $80.3\%$ to $0.7\%$.
In contrast, our pairwise variant achieves $8.2^\circ$ and
$70.4\%$ Acc@15$^\circ$, reducing the median error by
$15\times$ (\autoref{tab:main_results}(a)), highlighting
that rotation equivariance alone does not ensure consistency
across partial observations of different instances.

Our canonical variant also demonstrates substantial improvements,
achieving $3.4^\circ$ absolute median error and $82.9\%$
Acc@15$^\circ$ (\autoref{tab:main_results}(b)).
The best competing median error is $25.4^\circ$ (SE3-Pose),
while the highest baseline Acc@15$^\circ$ is only $50.1\%$
(SE(3)-eSCOPE, with $60.4^\circ$ median error).
These results show the importance of semantic
guidance for orientation estimation despite missing
geometry, both between instances and from a single observation.

\begin{figure}[t]
\captionsetup{font=footnotesize, skip=3pt}
\centering
\includegraphics[width=\columnwidth]{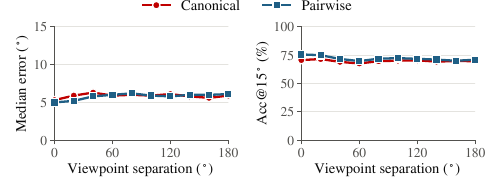}
\vspace{-0.6cm}
\caption{\textbf{Robustness to viewpoint separation.}
Median error varies by ${\leq}\,1.2^\circ$ and
Acc@15$^\circ$ by ${\leq}\,6$ points (${\leq}\,3$ beyond $20^\circ$).}
\label{fig:viewpoint_sweep}
\vspace{-0.5cm}
\end{figure}

\noindent\textbf{Robustness to viewpoint separation.}
We evaluate 959 cross-instance pairs while
varying the angular separation between viewing directions in the
shared canonical frame from $0^\circ$ to $180^\circ$.
Both formulations maintain nearly constant median
RRE ($\approx6^\circ$) and Acc@15$^\circ$ ($\approx70\%$)
throughout the sweep.
Alignment thus remains robust even when two observations
expose near-opposite regions of different instances (\autoref{fig:viewpoint_sweep}; details in the appendix).
\vspace{-0.15cm}
\subsection{Cross-Category Alignment}
\label{sec:exp_crosscat}

We next evaluate direct pairwise alignment between objects
from \emph{different semantic categories}, including partial observations. We evaluate 5{,}500 pairs spanning all 55
category combinations, using ShapeNet's shared canonical
orientation as ground truth (\autoref{tab:crosscat}).
While the pairwise model trained on same-category pairs struggles
to generalize across categories, training on mixed-category pairs
reduces the macro median RRE from $73.1^\circ$ to
$2.4^\circ$ on full objects and from $70.8^\circ$ to $9.9^\circ$
on partial observations.

This generalization comes at little cost to
same-category performance: the median RRE remains nearly
unchanged on full objects ($2.2^\circ$ vs.\ $2.3^\circ$)
and increases by only $1.5^\circ$ on partial observations
($8.2^\circ$ vs.\ $9.7^\circ$).
By construction, our canonical variant also supports
cross-category alignment through independently estimated
canonical poses, achieving $2.2^\circ$ and $7.7^\circ$
on full and partial observations, respectively.
Composing the canonical poses is more accurate on ShapeNet
cross-category partial pairs ($7.7^\circ$ vs.\ $9.9^\circ$), whereas
on real partial scans of OmniObject3D direct pairwise alignment is
more robust than composing canonical poses ($21.8^\circ$ vs.\
$34.8^\circ$; see the appendix).

This suggests that our semantically guided equivariant
representations capture shared orientation cues that extend
well beyond category-specific geometric correspondences.
Detailed per-category-pair results, including analysis of
related and unrelated categories, are provided in the appendix.

\begin{table}[t]
\renewcommand{\arraystretch}{0.88}
\captionsetup{font=footnotesize, skip=3pt}

\centering
\caption{
\textbf{Cross-category alignment}, macro over 55 category pairs (same-category: 11 categories).
Pairwise models are trained on same- or mixed-category pairs; canonical relative rotations are composed from per-object poses.
Relative rotation error; metrics as in \autoref{tab:main_results}; best per block in \textbf{bold}.
}
\label{tab:crosscat}
\resizebox{\columnwidth}{!}{
\begin{tabular}{l ccc|ccc}
\toprule
 & \multicolumn{3}{c|}{Complete objects} & \multicolumn{3}{c}{Partial observations} \\
Method & Med.\,$\downarrow$ & @5\,$\uparrow$ & @15\,$\uparrow$ & Med.\,$\downarrow$ & @5\,$\uparrow$ & @15\,$\uparrow$ \\
\midrule
\multicolumn{7}{l}{\makebox[0pt][l]{\emph{Cross-category pairs}}} \\
Pairwise, same-cat. training & 73.1 & 17.8 & 38.3 & 70.8 & 7.9 & 21.7 \\
Pairwise, mixed-cat. training & 2.4 & 78.3 & \textbf{90.3} & 9.9 & 31.0 & 66.8 \\
Canonical (composed) & \textbf{2.2} & \textbf{79.2} & 89.6 & \textbf{7.7} & \textbf{41.1} & \textbf{68.5} \\
\midrule
\multicolumn{7}{l}{\makebox[0pt][l]{\emph{Same-category pairs}}} \\
Pairwise, same-cat. training & 2.2 & 80.0 & \textbf{91.6} & 8.2 & 44.3 & \textbf{70.4} \\
Pairwise, mixed-cat. training & 2.3 & \textbf{80.1} & 91.1 & 9.7 & 36.5 & 67.4 \\
Canonical (composed) & \textbf{2.1} & 80.0 & 90.7 & \textbf{8.0} & \textbf{44.4} & 69.5 \\
\bottomrule
\end{tabular}
}
\vspace{-0.2cm}
\end{table}
\subsection{Zero-Shot Transfer to Real Scans}
\label{sec:exp_omni}

\begin{table}[t]
\renewcommand{\arraystretch}{0.88}
\captionsetup{font=footnotesize, skip=3pt}
\centering
\caption{
\textbf{Zero-shot transfer to OmniObject3D} real scans with ShapeNet-trained models (850 pairs, seven categories; per-category results in the appendix).
All canonicalization methods, including ours, are calibrated with one rotation per category from held-out objects; notation as in \autoref{tab:main_results}.
}
\label{tab:omni_main}
\resizebox{\columnwidth}{!}{
\begin{tabular}{l ccc|ccc}
\toprule
 & \multicolumn{3}{c|}{Complete scans} & \multicolumn{3}{c}{Partial scans} \\
Method & Med.\,$\downarrow$ & @5\,$\uparrow$ & @15\,$\uparrow$ & Med.\,$\downarrow$ & @5\,$\uparrow$ & @15\,$\uparrow$ \\
\midrule
\multicolumn{7}{l}{\makebox[0pt][l]{\emph{(a) Pairwise registration: relative rotation error}}} \\
BUFFER-X~\cite{Seo:ICCV:2025:BUFFERX} & 105.0 & 8.5 & 19.4 & 123.9 & 1.2 & 5.1 \\
EquivReg~\cite{Zhu:CoRL:2022:EquivReg} & 34.5 & 14.2 & 47.0 & 128.6 & 0.1 & 0.2 \\
Ours, pairwise & \textbf{5.7} & \textbf{52.5} & \textbf{79.4} & \textbf{21.8} & \textbf{14.5} & \textbf{49.2} \\
\midrule
\multicolumn{7}{l}{\makebox[0pt][l]{\emph{(b) Canonicalization: absolute pose error}}} \\
CHOIR$^\dagger$~\cite{Kim:ICML:2023:CHOIR} & 29.0 & 5.0 & 32.7 & 81.3 & 1.3 & 12.1 \\
SE(3)-eSCOPE$^\dagger$~\cite{Li:NeurIPS:2021:EquiPose} & 45.7 & 38.8 & 66.4 & 79.6 & 14.9 & 36.6 \\
HS-Pose$^{\diamond}$~\cite{Zheng:CVPR:2023:HSPose} & 24.0 & 6.5 & 40.3 & 78.4 & 0.1 & 3.9 \\
SE3-Pose$^{\diamond}$~\cite{Du:TIM:2025:SE3Pose} & 27.7 & 8.7 & 40.9 & 47.9 & 2.0 & 15.7 \\
Ours, canonical & \textbf{4.6} & \textbf{63.5} & \textbf{88.2} & \textbf{9.8} & \textbf{22.8} & \textbf{64.0} \\
\bottomrule
\end{tabular}
}
\vspace{-0.6cm}
\end{table}

We next test whether the orientation cues learned from synthetic
ShapeNet geometry generalize to real scanned objects. Without
fine-tuning, we evaluate the ShapeNet-trained models on
OmniObject3D~\cite{Wu:CVPR:2023:OmniObject3D}: 170 objects,
850 cross-instance pairs, and seven categories, using both complete
scans and independently rendered partial depth observations.
Each model uses the checkpoint trained for its observation regime.
Because OmniObject3D and ShapeNet use different canonical frames,
\emph{all} canonicalization models, including ours, receive the
same frame-only calibration: one rotation per category estimated
from 20\% of the scanned objects, evaluated over ten object-disjoint
splits.

On complete real scans, our pairwise method achieves $5.7^\circ$
macro median RRE, compared with $34.5^\circ$ for EquivReg
(\autoref{tab:omni_main}). Our canonical variant obtains $4.6^\circ$
absolute pose error, compared with $24.0^\circ$ for the strongest
baseline by macro median. This indicates that the orientation cues remain effective beyond synthetic data.

Partial real scans are substantially harder, combining a domain shift
with visibility changes. Our pairwise error rises to $21.8^\circ$
($49.2\%$ Acc@15$^\circ$), but remains well below the
registration baselines. The canonical variant is more stable,
reaching $9.8^\circ$ absolute error ($64.0\%$ Acc@15$^\circ$),
versus $47.9^\circ$ for the strongest competitor.
For the relative rotation between two such scans, however, direct
pairwise alignment is more accurate than composing two canonical
estimates, whose errors compound (see the appendix).

\subsection{Canonicalization Consistency}
\label{sec:exp_condor}
We evaluate the consistency of predicted canonical frames
across different instances and partial observations,
comparing with ConDor~\cite{Sajnani:CVPR:2022:ConDor}.
ConDor supports complete and partial point clouds, but its
predicted $O(3)$ frames may contain reflections, which its
authors acknowledge can degrade registration accuracy.
We therefore use Chamfer-based consistency metrics.
We retrain ConDor on our ShapeNet split using its F+P
configuration and a depth-based adaptation, evaluating
both methods on identical observations.
Using ConDor's IC, CC, and GC metrics and our partial
extension (PCC), our method achieves the lowest
cross-instance consistency errors, including $6.4$ PCC
versus $17.3$ for ConDor (\autoref{tab:condor}).
Unlike self-supervised ConDor, our method uses
ground-truth rotation supervision (see appendix for details).

\begin{table}[t]
\renewcommand{\arraystretch}{0.88}
\captionsetup{font=footnotesize, skip=3pt}

\centering
\caption{
\textbf{Consistency comparison with ConDor}~\cite{Sajnani:CVPR:2022:ConDor}, retrained on our split; 2{,}076 test objects, identical inputs.
(F+P): its full+partial recipe; (depth): its depth-map recipe on our depth crops.
IC, CC, GC: ConDor's instance, category, and ground-truth consistency; PCC: our partial cross-instance variant.
Chamfer $\times 10^{3}$, macro over categories ($\downarrow$); best in \textbf{bold}.
}
\label{tab:condor}
\footnotesize
\begin{tabular}{l ccc cc}
\toprule
& \multicolumn{3}{c}{Full objects} & \multicolumn{2}{c}{Partial depth} \\
\cmidrule(lr){2-4}\cmidrule(lr){5-6}
Method & IC\,$\downarrow$ & CC\,$\downarrow$ & GC\,$\downarrow$ & IC\,$\downarrow$ & PCC\,$\downarrow$ \\
\midrule
ConDor (F+P)   & 3.3 & 11.3 & 8.9 & 4.8 & 17.3 \\
ConDor (depth) & 17.0 & 29.9 & 25.8 & \textbf{1.4} & 23.8 \\
Ours           & \textbf{0.4} & \textbf{8.6} & \textbf{1.4} & 4.0 & \textbf{6.4} \\
\bottomrule
\end{tabular}
\vspace{-0.1cm}
\end{table}

\subsection{Ablation Study}
\label{sec:ablation}

\begin{table}[t]
\renewcommand{\arraystretch}{0.88}
\captionsetup{font=footnotesize, skip=3pt}

\centering
\caption{
\textbf{Ablation of semantic guidance, semantic source, and normals.}
Metrics as in \autoref{tab:main_results}; best per block in \textbf{bold}.
}
\label{tab:ablation_main}
\resizebox{\columnwidth}{!}{
\begin{tabular}{lcccc}
\toprule
& \multicolumn{2}{c}{Full objects} & \multicolumn{2}{c}{Partial depth} \\
\cmidrule(lr){2-3}\cmidrule(lr){4-5}
Configuration & Med.\,$\downarrow$ & @15\,$\uparrow$ & Med.\,$\downarrow$ & @15\,$\uparrow$ \\
\midrule
Pairwise, mean-pool, EquivReg~\cite{Zhu:CoRL:2022:EquivReg} (no DINO)
& 5.7 & 80.3 & 123.5 & 0.7 \\
Pairwise, $+$ normals (no DINO)
& 2.0 & 86.2 & 101.4 & 31.5 \\
Pairwise, $+$ normals $+$ Concerto
& \textbf{1.9} & 89.3 & 67.2 & 43.8 \\
Pairwise, $+$ normals $+$ Utonia
& 2.0 & \textbf{92.2} & 49.2 & 39.7 \\
Pairwise, $+$ normals $+$ DINO (Ours)
& 2.2 & 91.6 & \textbf{8.2} & \textbf{70.4} \\
\midrule
Canonical, XYZ (no DINO)
& 21.7 & 61.9 & 89.3 & 21.4 \\
Canonical, $+$ normals (no DINO)
& 16.0 & 83.9 & 37.8 & 49.1 \\
Canonical, $+$ normals $+$ Concerto
& 1.5 & 91.3 & 24.1 & 54.0 \\
Canonical, $+$ normals $+$ Utonia
& 1.4 & 94.6 & 20.6 & 54.4 \\
Canonical, $+$ normals $+$ DINO (Ours)
& \textbf{1.2} & \textbf{95.1} & \textbf{3.4} & \textbf{82.9} \\
\bottomrule
\end{tabular}
}
\vspace{-0.3cm}
\end{table}

\noindent\textbf{Role of geometry and semantic guidance.}
\autoref{tab:ablation_main} reveals that while equivariance and
surface normals suffice for accurate alignment of complete
objects, they are insufficient under partial observations.
Adding normals leaves EquivReg's partial-view error near chance
($123.5^\circ$ and $101.4^\circ$), whereas semantic guidance
reduces it to $8.2^\circ$.
Our canonical model improves from $89.3^\circ$
with XYZ alone to $37.8^\circ$ with normals, and to
$3.4^\circ$ with semantic guidance.
Directly regressing canonical coordinates from
semantic descriptors, as in NOCS~\cite{Wang:CVPR:2019:NOCS},
yields $20.2^\circ$ on partial objects
(see the appendix).
These findings highlight the complementarity of semantic
guidance and equivariant geometry, particularly when
different object regions are observed.

\noindent\textbf{Choice of semantic representation.}
We compare our distilled DINOv2 features with pretrained
Concerto~\cite{Zhang:NeurIPS:2025:Concerto} and
Utonia~\cite{Zhang:ICML:2026:Utonia}.
While Utonia performs comparably on complete objects,
its performance deteriorates substantially on partial inputs,
as does Concerto's.
Thus, strong full-object representations alone
are insufficient: semantic features must remain consistent
across rotations and changes in visibility.
Unlike these general-purpose encoders, our predictor is
trained on rotated partial observations to recover
DINOv2 features, encouraging the part-level
consistency required by our pooling.
Further analyses are in the appendix.

\section{Discussion and Limitations}
\label{sec:discussion}

Our results highlight that cross-instance alignment requires
understanding \emph{what} structures are observed and \emph{how} they are oriented.
Combining semantic guidance with equivariant geometric features
enables alignment across different visible regions,
even under near-opposite viewpoints and across semantic categories.

Nevertheless, recovering a unique $SO(3)$ rotation from geometry
alone is inherently ambiguous for symmetric objects or partial
views lacking distinctive structures. We therefore exclude
intrinsically ambiguous objects while retaining challenging partial
observations. Although our method transfers to real scans without
fine-tuning, partial observations remain challenging under domain
shift. Future work could explore uncertainty-aware alignment,
estimating registration confidence based on the visibility and
informativeness of the observed geometry.

\section{Conclusion}
\label{sec:conclusion}

We presented a method for cross-instance and cross-category
alignment of complete and partial point clouds under arbitrary
$\mathrm{SO}(3)$ rotations, using only 3D point coordinates.
By combining geometry-predicted semantic descriptors with
$\mathrm{SO}(3)$-equivariant features through semantically
guided pooling, our method enables correspondence-free
partial-to-partial alignment, even with little or no shared
visible structure. A learnable canonical feature reference enables independent single-object canonicalization.
Experiments show substantial improvements over
existing methods, robustness to viewpoint changes, and
zero-shot transfer to real scans.
These results highlight the importance of combining
\emph{what} structures are observed with \emph{how}
they are oriented for alignment beyond shared geometry.

{
    \small
    \bibliographystyle{ieeenat_fullname}
    \bibliography{main}
}

\clearpage
\counterwithin{table}{section}
\counterwithin{figure}{section}
\renewcommand{\thesubfigure}{(\alph{subfigure})}
\captionsetup[sub]{labelformat=simple}
\makeatletter\setlength{\@fptop}{0pt}\makeatother
\newcommand{\suppnumberingnote}{Tables and figures numbered by section (\eg, Table~A.1) are in this appendix; tables, figures, and sections with plain numbers (\eg, Table~1) are in the main paper.}
\appendix
\onecolumn

\begin{center}{\Large\textbf{Appendix}}\end{center}
\vspace{0.5em}

\noindent
In this appendix, we provide additional quantitative and qualitative results, analyses, and implementation details that complement the main paper.

\section*{Contents}
\begin{enumerate}
    \item \hyperref[sec:appendix_percat]{Appendix~\ref*{sec:appendix_percat}} -- Detailed category-wise results on ShapeNet and zero-shot transfer to OmniObject3D.
    \item \hyperref[sec:appendix_qualitative]{Appendix~\ref*{sec:appendix_qualitative}} -- Qualitative results for pairwise registration and canonicalization of partial observations, compared with competing methods.
    \item \hyperref[sec:appendix_overlap]{Appendix~\ref*{sec:appendix_overlap}} -- A controlled analysis of alignment performance across different viewpoint separations and visible object regions.
    \item \hyperref[sec:appendix_condor]{Appendix~\ref*{sec:appendix_condor}} -- Evaluation protocol, metric definitions, and complete-object results for the consistency comparison with ConDor (\autoref{sec:exp_condor}).
   
    \item \hyperref[sec:appendix_abspose]{Appendix~\ref*{sec:appendix_abspose}} --
    Composed relative rotation evaluation of canonicalization
    methods and comparison with direct pairwise alignment.
    \item \hyperref[sec:appendix_crosscat]{Appendix~\ref*{sec:appendix_crosscat}} -- Cross-category registration with same-category training (zero-shot transfer) and mixed-category training.
    \item \hyperref[sec:appendix_equivariance]{Appendix~\ref*{sec:appendix_equivariance}} -- Empirical assessment of the $\mathrm{SO}(3)$-equivariance of the semantically guided pooled representation and the effect of equivariance deviations on rotation estimation.
    \item \hyperref[sec:appendix_complementarity]{Appendix~\ref*{sec:appendix_complementarity}} -- Ablations examining the complementary contributions of semantic descriptors and $\mathrm{SO}(3)$-equivariant geometric features.
    \item \hyperref[sec:appendix_impl]{Appendix~\ref*{sec:appendix_impl}} -- Input normalization, surface-normal estimation, supervision and optimization details, training-observation sampling, and the truncated geodesic loss.
\end{enumerate}
\ifdefined\suppnumberingnote\medskip\noindent\suppnumberingnote\par\fi
\clearpage
\section{Per-Category Results}
\label{sec:appendix_percat}

\paragraph{Datasets and evaluation metrics.}
We report category-wise results on $11$ rigid object categories from ShapeNet: airplane, bus, car, chair, guitar, laptop, motorcycle, pistol, rifle, sofa, and watercraft. For the zero-shot evaluation on OmniObject3D, we consider the seven categories shared with ShapeNet for which real-object scans are available: airplane, bus, car, chair, motorcycle, sofa, and watercraft.

\autoref{tab:full_main} and \autoref{tab:partial_main} provide the complete-object and partial-observation results on ShapeNet, respectively, complementing the aggregate results in \autoref{tab:main_results}. Corresponding results on OmniObject3D are given in \autoref{tab:omni}, complementing \autoref{tab:omni_main}. All per-category rotation errors are reported as medians in degrees. The \emph{Overall} column denotes the unweighted mean of the per-category median errors, while \emph{Acc@15} denotes the macro-averaged percentage of predictions with an angular error within $15^\circ$. Pairwise registration is evaluated using relative rotation error, whereas canonicalization is evaluated using absolute pose error; these are distinct evaluation protocols. For canonicalization, each endpoint of the $10{,}380$ test pairs is evaluated independently, yielding $20{,}760$ observations.

\paragraph{Canonical-frame calibration.}
CHOIR and SE(3)-eSCOPE learn canonical frames that
may differ from ShapeNet's by a category-dependent
rotation. We therefore estimate a calibration rotation
$\mathbf{Q}_c\in SO(3)$ for each category from held-out
validation data, by projecting the chordal mean of
$\mathbf{R}_i^\top\hat{\mathbf{R}}_i$ onto $SO(3)$.
Predictions are corrected as
$\hat{\mathbf{R}}\mathbf{Q}_c^\top$.
Our method, HS-Pose, and SE3-Pose are supervised in
the ShapeNet frame and require no calibration.
For OmniObject3D, all canonicalization methods are
calibrated to account for differences in canonical
orientations between datasets.

\paragraph{Complete-object registration on ShapeNet.}
As shown in \autoref{tab:full_main}, our pairwise formulation achieves an overall error of $2.2^\circ$, compared with $5.7^\circ$ for the strongest baseline, EquivReg, and increases Acc@15 from $80.3\%$ to $91.6\%$. The improvement is consistent across all $11$ categories. Under the absolute-pose evaluation protocol, our canonical formulation achieves an overall error of $1.2^\circ$ and an Acc@15 of $95.1\%$, compared with $7.1^\circ$ and $78.5\%$, respectively, for the strongest baseline, SE3-Pose.

\begin{table}[!ht]
\renewcommand{\arraystretch}{0.88}
\captionsetup{font=footnotesize, skip=3pt}

\centering
\caption{\textbf{Category-wise performance on complete ShapeNet objects.}
(a) Pairwise registration, evaluated using relative rotation error; (b) canonicalization, evaluated using absolute pose error. Errors are reported in degrees (lower is better); Acc@15 is reported as a percentage (higher is better). The Overall column is the mean of per-category medians. Aggregate results are reported in \autoref{tab:main_results}. Method markers ($^\dagger$, $^{\diamond}$) are defined in \autoref{tab:main_results}.}
\label{tab:full_main}
\resizebox{\columnwidth}{!}{
\begin{tabular}{lccccccccccc|cc}
\toprule
Method & Airpl. & Bus & Car & Chair & Guitar & Laptop & Motor. & Pistol & Rifle & Sofa & Water. & \textbf{Overall} & Acc@15 \\
\midrule
\multicolumn{14}{l}{\emph{(a) Pairwise registration: relative rotation error}} \\
FGR~\cite{zhou:ECCV:2016:FGR}
& 131.7 & 155.2 & 154.4 & 131.5 & 130.9 & 130.6 & 154.1 & 138.3 & 140.8 & 145.9 & 139.7 & 141.2 & 6.4 \\
REGTR~\cite{yew:CVPR:2022:regtr}
& 155.4 & 161.8 & 156.2 & 130.7 & 159.6 & 130.9 & 151.0 & 148.3 & 159.7 & 142.9 & 148.9 & 149.6 & 5.0 \\
RAP~\cite{Pan:ECCV:2026:RAP}
& 23.6 & 173.1 & 160.7 & 93.6 & 141.2 & 126.1 & 100.1 & 114.7 & 166.0 & 121.5 & 163.9 & 125.9 & 12.5 \\
BUFFER-X~\cite{Seo:ICCV:2025:BUFFERX}
& 100.7 & 129.9 & 126.2 & 126.2 & 125.5 & 124.0 & 127.0 & 139.5 & 144.7 & 124.5 & 133.8 & 127.5 & 8.8 \\
EquivReg~\cite{Zhu:CoRL:2022:EquivReg}
& 4.0 & 10.0 & 3.0 & 9.3 & 1.9 & 3.2 & 4.4 & 3.8 & 4.5 & 9.0 & 9.3 & 5.7 & 80.3 \\
Ours, pairwise
& \textbf{1.7} & \textbf{1.6} & \textbf{1.4} & \textbf{4.7} & \textbf{1.4} & \textbf{1.7} & \textbf{2.1} & \textbf{1.6} & \textbf{2.3} & \textbf{2.6} & \textbf{3.7} & \textbf{2.2} & \textbf{91.6} \\
\midrule
\multicolumn{14}{l}{\emph{(b) Canonicalization: absolute pose error}} \\
CHOIR$^\dagger$~\cite{Kim:ICML:2023:CHOIR}
& 7.5 & 14.9 & 4.1 & 8.4 & 3.7 & 4.2 & 9.4 & 3.4 & 5.7 & 10.0 & 19.0 & 8.2 & 76.6 \\
SE(3)-eSCOPE$^\dagger$~\cite{Li:NeurIPS:2021:EquiPose}
& 1.2 & 6.6 & 1.4 & 7.6 & 1.5 & 8.2 & 2.8 & 4.6 & 2.4 & 4.6 & 41.6 & 7.5 & 76.1 \\
HS-Pose$^{\diamond}$~\cite{Zheng:CVPR:2023:HSPose}
& 7.4 & 12.4 & 7.0 & 9.3 & 9.7 & 10.2 & 9.1 & 8.3 & 7.9 & 9.7 & 10.5 & 9.2 & 75.1 \\
SE3-Pose$^{\diamond}$~\cite{Du:TIM:2025:SE3Pose}
& 6.3 & 8.0 & 5.0 & 7.7 & 4.8 & 4.5 & 8.9 & 4.8 & 6.3 & 10.6 & 11.5 & 7.1 & 78.5 \\
Ours, canonical
& \textbf{0.7} & \textbf{0.7} & \textbf{0.8} & \textbf{2.3} & \textbf{0.8} & \textbf{1.4} & \textbf{1.3} & \textbf{1.0} & \textbf{1.3} & \textbf{1.4} & \textbf{1.9} & \textbf{1.2} & \textbf{95.1} \\
\bottomrule
\end{tabular}
}
\end{table}

\paragraph{Partial-observation registration on ShapeNet.}
\autoref{tab:partial_main} evaluates independently observed partial point clouds of different object instances, obtained from single-view depth observations. This setting is substantially more challenging than complete-object alignment because the two inputs may expose different object regions. Nevertheless, our pairwise model achieves an overall relative rotation error of $8.2^\circ$ and an Acc@15 of $70.4\%$, whereas none of the competing pairwise methods is effective in this setting ($123.5^\circ$--$147.5^\circ$, Acc@15 of at most $5.0\%$). This includes EquivReg, whose equivariant encoder achieves $5.7^\circ$ on complete objects but $123.5^\circ$ on partial observations: equivariance preserves \emph{how} the observed structures are oriented, but not \emph{what} structures are observed, so the mean-pooled features of observations that expose different regions no longer correspond. Our canonical model achieves an overall absolute pose error of $3.4^\circ$ and an Acc@15 of $82.9\%$, compared with $25.4^\circ$ for the lowest-error baseline, SE3-Pose, and $50.1\%$ for the highest-accuracy baseline, SE(3)-eSCOPE. Our canonical model yields the lowest median error in nine of the eleven categories; SE(3)-eSCOPE performs better on chair and motorcycle. These results indicate that the proposed representations retain useful orientation information despite substantial differences in visible geometry.

\begin{table}[!ht]
\renewcommand{\arraystretch}{0.88}
\captionsetup{font=footnotesize, skip=3pt}

\centering
\caption{\textbf{Category-wise performance on partial ShapeNet observations.}
Each pair comprises independent single-view depth observations of different object instances. (a) Pairwise relative rotation error; (b) canonical absolute pose error. The aggregation and metric conventions follow \autoref{tab:full_main}. Method markers ($^\dagger$, $^{\diamond}$) are defined in \autoref{tab:main_results}.}
\label{tab:partial_main}
\resizebox{\columnwidth}{!}{
\begin{tabular}{lccccccccccc|cc}
\toprule
Method & Airpl. & Bus & Car & Chair & Guitar & Laptop & Motor. & Pistol & Rifle & Sofa & Water. & \textbf{Overall} & Acc@15 \\
\midrule
\multicolumn{14}{l}{\emph{(a) Pairwise registration: relative rotation error}} \\
FGR~\cite{zhou:ECCV:2016:FGR}
& 134.4 & 141.5 & 138.3 & 131.5 & 132.3 & 135.2 & 142.3 & 134.2 & 133.9 & 135.1 & 133.5 & 135.7 & 2.3 \\
REGTR~\cite{yew:CVPR:2022:regtr}
& 154.6 & 150.8 & 152.5 & 130.6 & 164.3 & 129.7 & 147.5 & 149.8 & 158.2 & 140.0 & 144.1 & 147.5 & 4.4 \\
RAP~\cite{Pan:ECCV:2026:RAP}
& 86.5 & 157.0 & 152.1 & 117.2 & 160.5 & 129.1 & 140.7 & 155.2 & 168.8 & 146.6 & 160.2 & 143.1 & 3.9 \\
BUFFER-X~\cite{Seo:ICCV:2025:BUFFERX}
& 135.9 & 134.9 & 138.9 & 128.2 & 148.1 & 113.5 & 142.1 & 140.5 & 141.8 & 127.6 & 135.1 & 135.1 & 5.0 \\
EquivReg~\cite{Zhu:CoRL:2022:EquivReg}
& 126.6 & 134.8 & 129.4 & 128.9 & 100.3 & 108.3 & 127.0 & 110.1 & 132.8 & 127.9 & 132.4 & 123.5 & 0.7 \\
Ours, pairwise
& \textbf{4.2} & \textbf{8.2} & \textbf{3.5} & \textbf{14.7} & \textbf{5.1} & \textbf{16.3} & \textbf{3.9} & \textbf{3.3} & \textbf{4.4} & \textbf{12.2} & \textbf{14.6} & \textbf{8.2} & \textbf{70.4} \\
\midrule
\multicolumn{14}{l}{\emph{(b) Canonicalization: absolute pose error}} \\
CHOIR$^\dagger$~\cite{Kim:ICML:2023:CHOIR}
& 10.5 & 133.5 & 47.9 & 21.9 & 11.7 & 82.4 & 37.5 & 7.9 & 12.5 & 63.2 & 66.3 & 45.0 & 33.9 \\
SE(3)-eSCOPE$^\dagger$~\cite{Li:NeurIPS:2021:EquiPose}
& 2.3 & 142.6 & 147.6 & \textbf{6.3} & 7.4 & 6.1 & \textbf{2.2} & 5.1 & 176.7 & 12.2 & 155.9 & 60.4 & 50.1 \\
HS-Pose$^{\diamond}$~\cite{Zheng:CVPR:2023:HSPose}
& 27.1 & 82.6 & 71.8 & 43.0 & 61.3 & 78.1 & 28.2 & 24.7 & 24.7 & 90.6 & 102.4 & 57.7 & 11.9 \\
SE3-Pose$^{\diamond}$~\cite{Du:TIM:2025:SE3Pose}
& 18.8 & 59.7 & 20.3 & 20.5 & 14.9 & 28.4 & 14.8 & 8.9 & 11.2 & 42.6 & 39.6 & 25.4 & 40.1 \\
Ours, canonical
& \textbf{1.6} & \textbf{2.0} & \textbf{1.5} & 6.9 & \textbf{2.9} & \textbf{4.2} & 2.6 & \textbf{2.3} & \textbf{2.7} & \textbf{4.8} & \textbf{6.4} & \textbf{3.4} & \textbf{82.9} \\
\bottomrule
\end{tabular}
}
\end{table}

\paragraph{Zero-shot generalization to OmniObject3D.}
To assess transfer beyond synthetic CAD models, we evaluate on real-object scans from OmniObject3D without training on this dataset (\autoref{tab:omni}). On complete objects, our pairwise formulation reduces the overall error from $34.5^\circ$ for EquivReg to $5.7^\circ$, while our canonical formulation achieves $4.6^\circ$, compared with $24.0^\circ$ for the lowest-error baseline, HS-Pose. Under partial observations, the corresponding errors are $21.8^\circ$ for our pairwise model and $9.8^\circ$ for our canonical model, versus $123.9^\circ$ and $47.9^\circ$ for the lowest-error baselines in their respective protocols. The accuracy gains are likewise consistent at the aggregate level. Although partial observations of real scans remain more challenging than complete inputs, these results demonstrate that both formulations transfer to previously unseen real-object geometry.

\begin{table}[!ht]
\renewcommand{\arraystretch}{0.88}
\captionsetup{font=footnotesize, skip=3pt}

\centering
\caption{\textbf{Category-wise zero-shot transfer to OmniObject3D.}
Results on complete and partial scans, evaluated separately for pairwise registration (relative rotation error) and canonicalization (absolute pose error). The Overall and Acc@15 metrics follow \autoref{tab:full_main}; aggregate results are summarized in \autoref{tab:omni_main}. Method markers ($^\dagger$, $^{\diamond}$) are defined in \autoref{tab:main_results}.}
\label{tab:omni}
\resizebox{0.85\columnwidth}{!}{
\begin{tabular}{lccccccc|cc}
\toprule
Method & Airpl. & Bus & Car & Chair & Motor. & Sofa & Water. & Overall & Acc@15 \\
\midrule
\multicolumn{10}{l}{\textbf{Complete scans}} \\
\multicolumn{10}{l}{\emph{(a) Pairwise registration: relative rotation error}} \\
BUFFER-X~\cite{Seo:ICCV:2025:BUFFERX} & 95.7 & 86.7 & 109.6 & 108.8 & 122.4 & 96.4 & 115.5 & 105.0 & 19.4 \\
EquivReg~\cite{Zhu:CoRL:2022:EquivReg} & 68.0 & 34.2 & 25.0 & 8.1 & 81.7 & 13.7 & 10.9 & 34.5 & 47.0 \\
Ours, pairwise & \textbf{4.1} & \textbf{8.7} & \textbf{4.9} & \textbf{4.1} & \textbf{10.8} & \textbf{3.9} & \textbf{3.2} & \textbf{5.7} & \textbf{79.4} \\
\multicolumn{10}{l}{\emph{(b) Canonicalization: absolute pose error}} \\
CHOIR$^\dagger$~\cite{Kim:ICML:2023:CHOIR} & 23.4 & 34.7 & 15.0 & 8.1 & 73.4 & 25.4 & 22.6 & 29.0 & 32.7 \\
SE(3)-eSCOPE$^\dagger$~\cite{Li:NeurIPS:2021:EquiPose} & 176.7 & 83.9 & \textbf{3.7} & 4.2 & 22.2 & 6.1 & 23.2 & 45.7 & 66.4 \\
HS-Pose$^{\diamond}$~\cite{Zheng:CVPR:2023:HSPose} & 26.3 & 47.1 & 18.6 & 9.3 & 40.5 & 11.2 & 15.1 & 24.0 & 40.3 \\
SE3-Pose$^{\diamond}$~\cite{Du:TIM:2025:SE3Pose} & 51.4 & 15.8 & 15.4 & 8.7 & 66.5 & 26.3 & 9.7 & 27.7 & 40.9 \\
Ours, canonical & \textbf{2.6} & \textbf{4.0} & 8.8 & \textbf{4.0} & \textbf{7.1} & \textbf{2.9} & \textbf{2.7} & \textbf{4.6} & \textbf{88.2} \\
\midrule
\multicolumn{10}{l}{\textbf{Partial scans}} \\
\multicolumn{10}{l}{\emph{(a) Pairwise registration: relative rotation error}} \\
BUFFER-X~\cite{Seo:ICCV:2025:BUFFERX} & 118.5 & 123.4 & 126.5 & 113.6 & 137.1 & 120.9 & 127.5 & 123.9 & 5.1 \\
EquivReg~\cite{Zhu:CoRL:2022:EquivReg} & 117.1 & 132.1 & 129.8 & 141.1 & 122.4 & 127.1 & 130.7 & 128.6 & 0.2 \\
Ours, pairwise & \textbf{12.1} & \textbf{39.9} & \textbf{23.9} & \textbf{8.7} & \textbf{32.2} & \textbf{18.7} & \textbf{17.2} & \textbf{21.8} & \textbf{49.2} \\
\multicolumn{10}{l}{\emph{(b) Canonicalization: absolute pose error}} \\
CHOIR$^\dagger$~\cite{Kim:ICML:2023:CHOIR} & 35.6 & 131.8 & 88.0 & 13.3 & 146.6 & 91.9 & 61.9 & 81.3 & 12.1 \\
SE(3)-eSCOPE$^\dagger$~\cite{Li:NeurIPS:2021:EquiPose} & 11.9 & 149.9 & 150.5 & \textbf{4.2} & \textbf{7.9} & 74.2 & 158.4 & 79.6 & 36.6 \\
HS-Pose$^{\diamond}$~\cite{Zheng:CVPR:2023:HSPose} & 56.9 & 87.4 & 108.4 & 31.1 & 67.5 & 93.2 & 104.4 & 78.4 & 3.9 \\
SE3-Pose$^{\diamond}$~\cite{Du:TIM:2025:SE3Pose} & 58.0 & 58.8 & 47.0 & 12.2 & 58.8 & 59.1 & 41.3 & 47.9 & 15.7 \\
Ours, canonical & \textbf{8.0} & \textbf{6.6} & \textbf{8.0} & 6.0 & 16.1 & \textbf{14.5} & \textbf{9.5} & \textbf{9.8} & \textbf{64.0} \\
\bottomrule
\end{tabular}
}
\end{table}

\clearpage

\clearpage

\section{Qualitative Results}
\label{sec:appendix_qualitative}

\autoref{fig:appendix_qual_pairwise} and \autoref{fig:appendix_qual_canonical}
show qualitative results for pairwise registration and canonicalization,
respectively, on partial depth observations from the ShapeNet test set,
with one example per category.

\newlength{\qualw}\setlength{\qualw}{\linewidth}
\newlength{\qualc}\setlength{\qualc}{0.126428\qualw}
\newcommand{\qualhead}[1]{\makebox[\qualc][c]{\sffamily\footnotesize\begin{tabular}[t]{@{}c@{}}#1\end{tabular}}}

\begin{figure}[!h]
\centering
\makebox[\qualw][l]{\hspace*{0.115\qualw}\qualhead{\textbf{Source}}\qualhead{\textbf{Target}}\qualhead{\textbf{Ground truth}}\qualhead{\textbf{Ours}}\qualhead{\textbf{EquivReg}~\mdseries\cite{Zhu:CoRL:2022:EquivReg}}\qualhead{\textbf{BUFFER-X}~\mdseries\cite{Seo:ICCV:2025:BUFFERX}}\qualhead{\textbf{RAP}~\mdseries\cite{Pan:ECCV:2026:RAP}}}\\[1pt]
\includegraphics[width=\qualw]{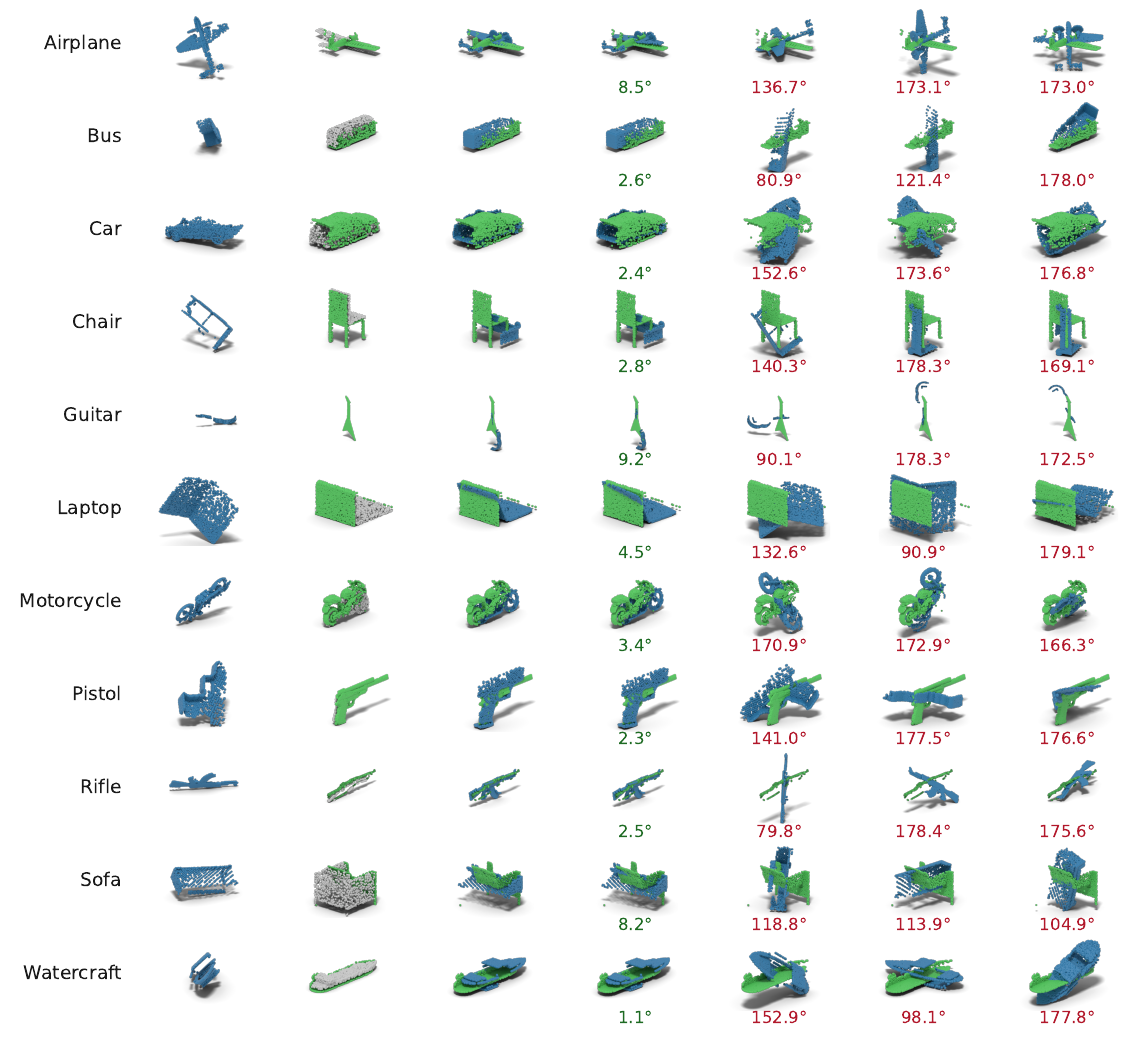}

\caption{\textbf{Qualitative results of pairwise registration
on partial observations.}
One test pair per category.
The source (blue) and target (green, with unobserved
regions shown in gray for reference) are displayed
at their original scales.
The ground-truth and predicted alignments are obtained
by applying the corresponding relative rotations
to the source.
For visualization, panels containing the target are
displayed in its canonical orientation.
Numbers indicate relative rotation errors
(green: $<15^\circ$; red: $\geq15^\circ$).}

\label{fig:appendix_qual_pairwise}
\end{figure}

\begin{figure}[p]
\centering
\makebox[\qualw][l]{\hspace*{0.115\qualw}\qualhead{\textbf{Input}}\qualhead{\textbf{Ground truth}}\qualhead{\textbf{Ours}}\qualhead{\textbf{SE3-Pose}~\mdseries\cite{Du:TIM:2025:SE3Pose}}\qualhead{\textbf{HS-Pose}~\mdseries\cite{Zheng:CVPR:2023:HSPose}}\qualhead{\textbf{CHOIR}~\mdseries\cite{Kim:ICML:2023:CHOIR}}\qualhead{\textbf{SE(3)-eSCOPE}~\mdseries\cite{Li:NeurIPS:2021:EquiPose}}}\\[1pt]
\includegraphics[width=\qualw]{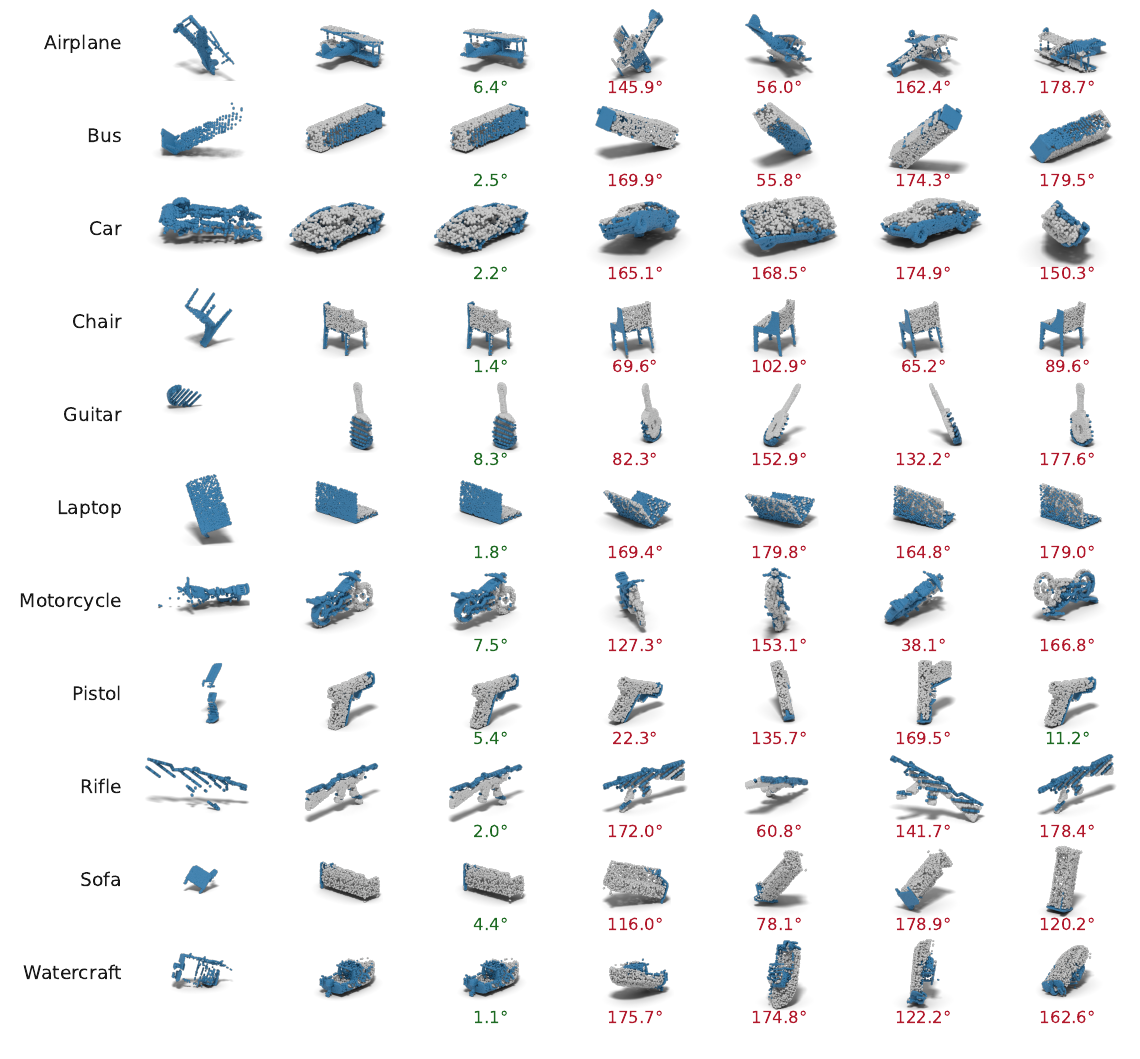}

\caption{\textbf{Qualitative results of canonicalization
on partial observations.}
One test observation per category.
The input (blue) is shown in its observed pose and at
its original scale.
The ground truth shows the observation in its canonical
orientation, with unobserved regions in gray for reference.
Each method transforms the observation into the canonical
frame using its predicted absolute rotation.
CHOIR and SE(3)-eSCOPE are calibrated as described in
\autoref{sec:appendix_percat}.
Numbers indicate absolute rotation errors
(green: $<15^\circ$; red: $\geq15^\circ$).}

\label{fig:appendix_qual_canonical}
\end{figure}

\clearpage

\section{Robustness to Viewpoint Separation}
\label{sec:appendix_overlap}

We evaluate robustness to viewpoint separation on $959$
cross-instance pairs spanning all $11$ categories.
We systematically vary the angular separation between the
two viewing directions to assess sensitivity to changes in
the visible object regions; unlike geometric overlap, this
separation is well defined across different instances.

\begin{figure}[!ht]
\centering
\begin{subfigure}{0.8\linewidth}
\centering
\includegraphics[width=\linewidth]{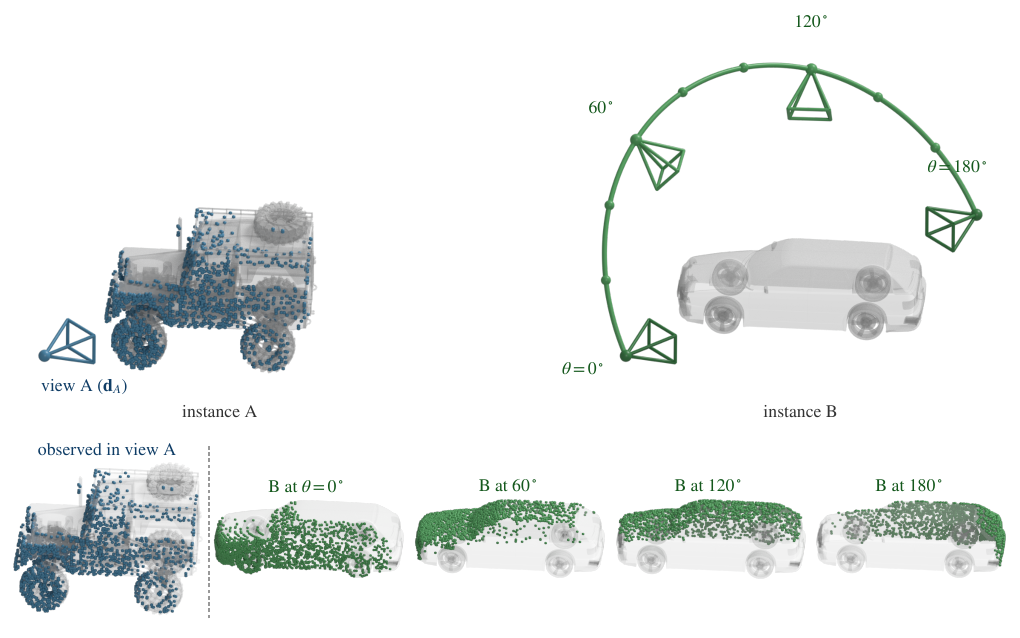}
\caption{Cross-instance car pair.}
\end{subfigure}\\[4pt]
\begin{subfigure}{0.8\linewidth}
\centering
\includegraphics[width=\linewidth]{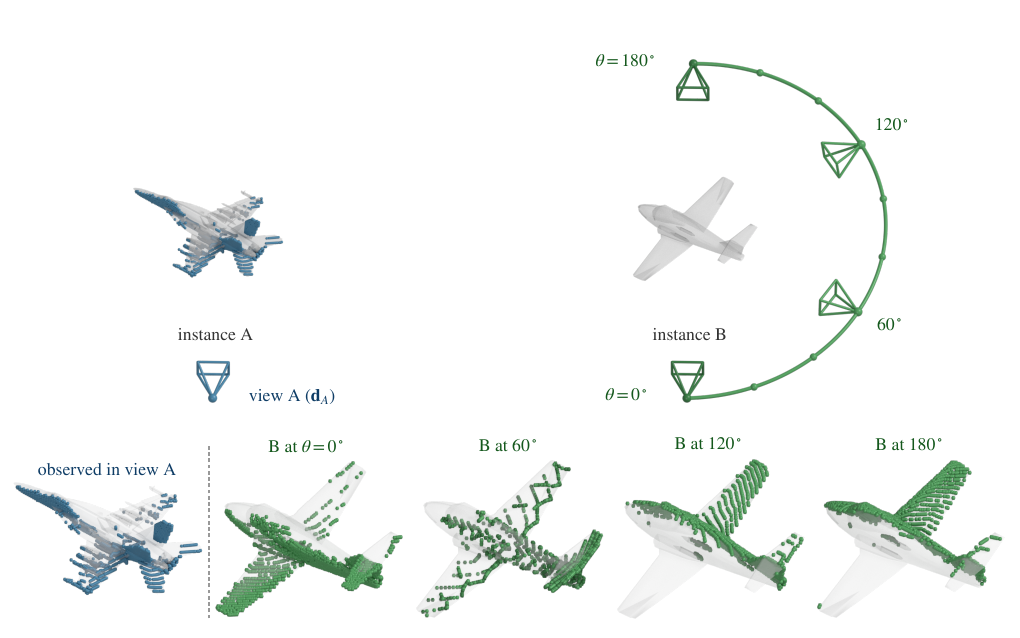}
\caption{Cross-instance airplane pair.}
\end{subfigure}
\caption{\textbf{Controlled viewpoint-separation experiment.}
Top: view $A$ (blue) remains fixed, while view $B$
(green) follows a semicircular trajectory from
$\theta=0^\circ$ to $\theta=180^\circ$.
Dots indicate the $10$ evaluated viewpoints; viewing
distances are schematic.
Bottom: the corresponding partial point-cloud inputs
($2{,}048$ points each).}
\label{fig:appendix_viewpoint_geometry}
\end{figure}

\paragraph{Evaluation protocol.}
For each pair, we independently sample and fix the object
rotations, the viewing direction $\mathbf{d}_A$ of view $A$,
and a unit vector $\mathbf{u}$ orthogonal to $\mathbf{d}_A$.
Both directions are defined in the shared canonical frame.
View $A$ remains fixed, while the viewing direction of
view $B$ follows
\begin{equation}
\mathbf{d}_B(\theta)
= \cos\theta\,\mathbf{d}_A
+ \sin\theta\,\mathbf{u},
\end{equation}
where $\theta\in\{0^\circ,20^\circ,\ldots,180^\circ\}$.
Thus, the two views observe their respective instances from
the same direction at $\theta=0^\circ$ and from opposite
directions at $\theta=180^\circ$.
The object rotations remain fixed throughout the sweep,
preserving the ground-truth relative rotation
$\mathbf{R}_{AB}=\mathbf{R}_B\mathbf{R}_A^\top$.
All observations are rendered as perspective depth crops
with a fixed $55^\circ$ field of view and deterministically
subsampled to $2{,}048$ points.
Each pair is evaluated at all $10$ separations, yielding
$9{,}590$ evaluations.
\autoref{fig:appendix_viewpoint_geometry} illustrates the
viewing configurations and corresponding partial observations.

\paragraph{Results.}
\autoref{tab:appendix_overlap} reports the numerical values
underlying \autoref{fig:viewpoint_sweep} in the main paper:
median rotation error, Acc@15$^\circ$, and the percentage of
large errors ($>150^\circ$) for both formulations.
Median errors remain within $5.3^\circ$--$6.3^\circ$
for canonical alignment and $5.0^\circ$--$6.2^\circ$
for pairwise alignment.
Acc@15$^\circ$ varies by at most $5.9$ percentage points,
while the frequency of large errors exhibits no systematic
increase with viewpoint separation.
These results demonstrate that both formulations maintain
stable alignment accuracy even under opposite viewing
directions, where the observations expose substantially
different object regions.

\begin{table}[!ht]
\centering
\small
\setlength{\tabcolsep}{6pt}
\caption{\textbf{Robustness to viewpoint separation.}
Results on $959$ cross-instance pairs at each angular
separation $\theta$.
We report median rotation error ($^\circ$, $\downarrow$),
Acc@15$^\circ$ (\%, $\uparrow$), and the percentage
of errors exceeding $150^\circ$
(Flip\%, $\downarrow$).}
\label{tab:appendix_overlap}
\begin{tabular}{c ccc ccc}
\toprule
 & \multicolumn{3}{c}{Canonical} &
   \multicolumn{3}{c}{Pairwise} \\
\cmidrule(lr){2-4}\cmidrule(lr){5-7}
$\theta$ & Med. & Acc@15 & Flip\% &
           Med. & Acc@15 & Flip\% \\
\midrule
$0^\circ$   & 5.3 & 70.7 & 14.0 & 5.0 & 75.7 & 10.3 \\
$20^\circ$  & 5.9 & 71.6 & 12.0 & 5.2 & 75.0 & 9.4 \\
$40^\circ$  & 6.3 & 69.1 & 13.6 & 5.8 & 71.7 & 12.4 \\
$60^\circ$  & 5.9 & 67.7 & 13.3 & 6.0 & 69.8 & 12.6 \\
$80^\circ$  & 6.0 & 69.7 & 12.9 & 6.2 & 71.9 & 12.7 \\
$100^\circ$ & 5.9 & 70.2 & 12.3 & 5.9 & 72.4 & 12.4 \\
$120^\circ$ & 6.1 & 70.5 & 12.0 & 5.8 & 71.8 & 12.3 \\
$140^\circ$ & 5.8 & 69.3 & 12.1 & 6.0 & 71.1 & 13.2 \\
$160^\circ$ & 5.6 & 69.9 & 13.1 & 6.0 & 70.1 & 12.9 \\
$180^\circ$ & 5.9 & 69.7 & 13.6 & 6.1 & 71.0 & 11.9 \\
\bottomrule
\end{tabular}
\end{table}

\clearpage

\section{Consistency Comparison with ConDor}
\label{sec:appendix_condor}

We provide additional details for the comparison with
ConDor~\cite{Sajnani:CVPR:2022:ConDor}, presented in
\autoref{sec:exp_condor}. Since ConDor predicts frames
in $O(3)$ that may contain reflections, geodesic
$SO(3)$ rotation errors are not directly applicable.
We therefore adopt the Chamfer-based consistency metrics
proposed by ConDor.
For partial observations, however, directly comparing
canonicalized point clouds can be misleading: different
views may expose disjoint regions, while reflections
may yield low Chamfer distances without representing
valid rotations. We address this by evaluating the
predicted frames on a common complete reference shape.

\paragraph{Evaluation protocol.}
We retrain ConDor on the same ShapeNet training split
as our models, using two configurations:
\emph{ConDor (F+P)} follows its full-and-partial
protocol, including random $50\%$ half-space crops,
while \emph{ConDor (depth)} follows its depth-map
protocol, adapted to our single-view depth observations.
Both configurations use $300$ effective training
epochs. Following ConDor, we select the frame with
the lowest reconstruction error among five predictions.

We evaluate on $2{,}076$ test objects from $11$
categories, using identical rotations and observations.
Each method receives inputs at its native density,
i.e., the number of points it was trained on.
All Chamfer distances are computed on identical
evaluation clouds, regardless of the input density
used for frame estimation.
We use symmetric squared Chamfer distance (CD)
on centered, unit-ball-normalized point clouds.

\paragraph{Consistency metrics.}
Let $\hat{\mathbf{Q}}(\mathbf{X})\in O(3)$ denote a
predicted canonical frame, with
$\operatorname{canon}(\mathbf{X})=
\mathbf{X}\hat{\mathbf{Q}}(\mathbf{X})$.
We adopt three metrics from ConDor and introduce
a fourth for partial cross-instance evaluation:

\begin{itemize}
    \item \textbf{Instance consistency (IC):}
    CD between canonicalizations of the same object
    under two random rotations. For partial inputs,
    the same crop is used in both observations.

    \item \textbf{Category consistency (CC):}
    CD between canonicalized complete shapes of
    different instances within the same category.

    \item \textbf{Ground-truth consistency (GC):}
    Measures cross-instance frame agreement by
    applying predicted frames to a common shape,
    removing inter-instance geometric differences.

    \item \textbf{Partial cross-instance consistency (PCC):}
    Extends GC to frames estimated from independently
    rotated partial observations, using a shared
    complete reference shape.
\end{itemize}

Formally, given a partial observation $\mathbf{X}_i$,
a random rotation $\mathbf{R}_i\in SO(3)$, and a shared
complete reference $\mathbf{C}$, we define
\begin{equation}
\hat{\mathbf{C}}_i =
\mathbf{C}\mathbf{R}_i^\top
\hat{\mathbf{Q}}(\mathbf{X}_i\mathbf{R}_i^\top).
\end{equation}
For two instances $i$ and $j$, we compute
\begin{equation}
\mathrm{PCC} =
\mathrm{CD}(\hat{\mathbf{C}}_i,\hat{\mathbf{C}}_j).
\end{equation}
Using identical complete geometry isolates frame
consistency from differences in visible regions,
while allowing comparison of potentially reflected
frames. We report IC for both observation types,
CC and GC for complete objects, and PCC for partial
observations. CC, GC, and PCC use $500$ random
instance pairs per category, with a fixed category-wise
reference shape for GC and PCC. Results are
macro-averaged over categories.

\paragraph{Results.}
As shown in \autoref{tab:appendix_condor_full},
our method achieves lower cross-instance consistency
errors than ConDor, with GC of $1.4$ versus $8.9$
on complete objects and PCC of $6.4$ versus $17.3$
on partial observations (ConDor F+P).
ConDor (depth) achieves lower partial IC
($1.4$ versus $4.0$), the property its self-supervised
training targets: it learns to canonicalize each shape
consistently under rotation, without cross-instance
supervision. However, it yields substantially higher
PCC ($23.8$ versus $6.4$), indicating that
instance consistency does not necessarily translate
to cross-instance consistency.

\begin{table}[h]
\centering
\small
\setlength{\tabcolsep}{3pt}
\caption{\textbf{Consistency comparison with ConDor} (as in \autoref{tab:condor}).
Each method receives inputs at its native density.
Chamfer distance $\times 10^3$, macro over categories
($\downarrow$); best in \textbf{bold}.}
\label{tab:appendix_condor_full}
\begin{tabular}{l ccc cc}
\toprule
& \multicolumn{3}{c}{Full objects}
& \multicolumn{2}{c}{Partial depth} \\
\cmidrule(lr){2-4}\cmidrule(lr){5-6}
Method & IC & CC & GC & IC & PCC \\
\midrule
ConDor (F+P)
& 3.3 & 11.3 & 8.9 & 4.8 & 17.3 \\
ConDor (depth)
& 17.0 & 29.9 & 25.8 & \textbf{1.4} & 23.8 \\
Ours
& \textbf{0.4} & \textbf{8.6} & \textbf{1.4}
& 4.0 & \textbf{6.4} \\
\bottomrule
\end{tabular}
\end{table}


\clearpage
\section{Composed Relative Rotation and Pairwise Comparison}
\label{sec:appendix_abspose}

While canonicalization methods are evaluated using
absolute rotation error in the main paper, their
predictions can also be composed to estimate the
relative rotation between two observations:
\begin{equation}
\hat{\mathbf{R}}_{AB}
=
\hat{\mathbf{R}}_B\hat{\mathbf{R}}_A^\top.
\end{equation}
This enables a direct comparison with pairwise
registration under the same evaluation protocol.
For same-category pairs, the shared frame calibration
(\autoref{sec:appendix_percat}) cancels under composition.
\autoref{tab:appendix_composed} reports the resulting
relative rotation errors on the test pairs of the
main benchmark.

Our canonical model achieves $2.1^\circ$ on complete
objects and $8.0^\circ$ on partial observations,
with Acc@15$^\circ$ of $90.7\%$ and $69.5\%$,
respectively.
In contrast, SE(3)-eSCOPE exhibits large composed
errors in several categories, despite relatively
accurate absolute predictions, indicating inconsistent
orientation estimates across instances.
Our method maintains accurate relative orientations
across both observation settings.

\begin{table*}[h]
\centering
\caption{\textbf{Composed relative rotation error of
canonicalization methods.}
Relative rotations are obtained as
$\hat{\mathbf{R}}_B\hat{\mathbf{R}}_A^\top$ on the
test pairs of \autoref{tab:full_main} and
\autoref{tab:partial_main}.
Per-category values are median errors ($^\circ$,
$\downarrow$); Overall is the mean of category medians,
and Acc@15 is macro accuracy (\%, $\uparrow$).}
\label{tab:appendix_composed}
\resizebox{\textwidth}{!}{
\begin{tabular}{lccccccccccc|cc}
\toprule
Method & Airpl. & Bus & Car & Chair & Guitar & Laptop & Motor. & Pistol & Rifle & Sofa & Water. & \textbf{Overall} & Acc@15 \\
\midrule
\multicolumn{14}{l}{\emph{Complete objects}} \\
CHOIR~\cite{Kim:ICML:2023:CHOIR}
& 14.6 & 26.6 & 6.4 & 13.6 & 5.6 & 7.0 & 15.6 & 4.3 & 10.1 & 15.8 & 38.6 & 14.4 & 59.6 \\
SE(3)-eSCOPE~\cite{Li:NeurIPS:2021:EquiPose}
& 3.0 & 177.7 & 2.1 & 11.5 & 2.5 & 177.2 & 4.3 & 6.6 & 3.6 & 8.3 & 173.7 & 51.9 & 66.1 \\
HS-Pose~\cite{Zheng:CVPR:2023:HSPose}
& 12.1 & 25.3 & 10.8 & 13.7 & 17.9 & 17.7 & 14.0 & 12.4 & 11.8 & 17.1 & 18.4 & 15.6 & 51.6 \\
SE3-Pose~\cite{Du:TIM:2025:SE3Pose}
& 14.4 & 15.6 & 8.1 & 13.5 & 8.2 & 7.9 & 14.4 & 7.7 & 10.7 & 18.2 & 23.9 & 13.0 & 59.1 \\
Ours, canonical
& \textbf{1.3} & \textbf{1.4} & \textbf{1.2} & \textbf{4.1} & \textbf{1.4} & \textbf{2.2} & \textbf{2.0} & \textbf{1.6} & \textbf{2.0} & \textbf{3.1} & \textbf{3.3} & \textbf{2.1} & \textbf{90.7} \\
\midrule
\multicolumn{14}{l}{\emph{Partial observations}} \\
CHOIR~\cite{Kim:ICML:2023:CHOIR}
& 20.4 & 134.9 & 82.4 & 47.9 & 20.3 & 98.6 & 45.4 & 13.4 & 20.9 & 98.3 & 107.9 & 62.8 & 19.8 \\
SE(3)-eSCOPE~\cite{Li:NeurIPS:2021:EquiPose}
& 4.3 & 177.5 & 174.8 & \textbf{14.4} & 175.9 & 82.7 & \textbf{3.3} & 7.5 & 175.5 & 94.4 & 163.1 & 97.6 & 44.7 \\
HS-Pose~\cite{Zheng:CVPR:2023:HSPose}
& 52.9 & 103.4 & 101.9 & 77.7 & 80.9 & 91.0 & 53.4 & 44.5 & 53.1 & 109.1 & 116.3 & 80.4 & 3.7 \\
SE3-Pose~\cite{Du:TIM:2025:SE3Pose}
& 43.0 & 94.0 & 41.4 & 43.9 & 29.2 & 55.9 & 23.9 & 14.6 & 22.3 & 85.3 & 81.8 & 48.7 & 19.8 \\
Ours, canonical
& \textbf{3.2} & \textbf{5.2} & \textbf{2.6} & 14.7 & \textbf{5.6} & \textbf{15.9} & 4.3 & \textbf{4.2} & \textbf{5.5} & \textbf{12.5} & \textbf{14.7} & \textbf{8.0} & \textbf{69.5} \\
\bottomrule
\end{tabular}
}
\end{table*}

\paragraph{Direct pairwise versus composed canonical alignment.}
Both formulations are evaluated on the same relative
rotation task (\autoref{tab:appendix_heads}).
On ShapeNet, their performance is comparable:
$2.2^\circ$ versus $2.1^\circ$ on complete objects
and $8.2^\circ$ versus $8.0^\circ$ on partial
observations, for pairwise and composed canonical
alignment, respectively.
The pairwise formulation achieves slightly higher
Acc@15$^\circ$ in both settings.

Direct pairwise alignment performs better under domain
shift and weaker semantic guidance.
On partial OmniObject3D scans, it achieves $21.8^\circ$
relative error compared with $34.8^\circ$ for composed
canonical predictions, outperforming them across all
seven categories.
Similarly, on complete ShapeNet objects without DINO
features, pairwise alignment achieves $2.0^\circ$
compared with $10.1^\circ$ for composed canonical
alignment.
These results suggest that direct pairwise alignment
is less sensitive to inconsistent absolute pose estimates,
particularly under domain shift or reduced semantic
guidance.

\begin{table}[h]
\centering
\small
\setlength{\tabcolsep}{4pt}
\caption{\textbf{Direct pairwise versus composed
canonical alignment.}
Relative rotation error (RRE): mean of category-wise
medians ($^\circ$, $\downarrow$); Acc: macro
Acc@15$^\circ$ (\%, $\uparrow$).
Canonical predictions are composed as
$\hat{\mathbf{R}}_B\hat{\mathbf{R}}_A^\top$.
Best per row in \textbf{bold}.}
\label{tab:appendix_heads}
\begin{tabular*}{0.65\linewidth}{@{\extracolsep{\fill}}l cc cc}
\toprule
 & \multicolumn{2}{c}{Canonical} &
   \multicolumn{2}{c}{Pairwise} \\
\cmidrule(lr){2-3}\cmidrule(lr){4-5}
Setting & RRE & Acc & RRE & Acc \\
\midrule
\multicolumn{5}{l}{\emph{ShapeNet, full models}} \\
Complete objects
& \textbf{2.1} & 90.7 & 2.2 & \textbf{91.6} \\
Partial observations
& \textbf{8.0} & 69.5 & 8.2 & \textbf{70.4} \\
\midrule
\multicolumn{5}{l}{\emph{OmniObject3D, zero-shot}} \\
Partial scans
& 34.8 & 44.0 & \textbf{21.8} & \textbf{49.2} \\
\midrule
\multicolumn{5}{l}{\emph{ShapeNet, complete objects, semantic ablations}} \\
Normals only, no DINO
& 10.1 & 80.5 & \textbf{2.0} & \textbf{86.2} \\
Concerto
& 2.5 & 84.1 & \textbf{1.9} & \textbf{89.3} \\
Utonia
& 2.5 & 89.8 & \textbf{2.0} & \textbf{92.2} \\
\bottomrule
\end{tabular*}
\end{table}

\clearpage
\section{Cross-Category Registration}
\label{sec:appendix_crosscat}

We further evaluate registration across different object
categories. Our benchmark contains $5{,}500$ cross-category
pairs, with $100$ pairs for each of the $55$ category
combinations. All objects belong to the test split, with
independently sampled rotations and viewpoints, following
the main evaluation protocol. Ground-truth relative rotations
are defined using ShapeNet's shared canonical orientation.
Since this alignment is primarily a convention for unrelated
categories, we also report results on five semantically
related category pairs.

We consider two training settings:
\emph{same-category training}, i.e., our standard models,
which see no cross-category pairs (zero-shot transfer), and
\emph{mixed-category training}, where the pairwise
model is retrained with the second object's category sampled
uniformly at random. All other training settings remain
unchanged. Both settings use the same training categories
and are evaluated on unseen object instances.

\begin{table}[h]
\centering
\caption{\textbf{Cross-category registration.}
Mean of category-pair median RRE ($^\circ$, $\downarrow$)
and macro Acc@15$^\circ$ (\%, $\uparrow$).
Results are reported over all $55$ category combinations,
five related pairs, and the same-category benchmark.
Canonical relative rotations are obtained by composition.
}
\label{tab:appendix_crosscat}
\resizebox{0.85\columnwidth}{!}{   
\begin{tabular}{llccc}
\toprule
Model & Regime & All 55 pairs & 5 related pairs & Same-category \\
\midrule
Canonical (composed) & Complete & 2.2 / 89.6  & 1.9 / 91.8 & 2.1 / 90.7 \\
Canonical (composed) & Partial & 7.7 / 68.5  & 6.8 / 73.4 & 8.0 / 69.5 \\
\midrule
Pairwise, same-cat.\ training  & Complete & 73.1 / 38.3 & 5.5 / 90.0 & 2.2 / 91.6 \\
Pairwise, same-cat.\ training  & Partial & 70.8 / 21.7 & 13.0 / 58.4 & 8.2 / 70.4 \\
\midrule
Pairwise, mixed-cat.\ training & Complete & 2.4 / 90.3  & 2.5 / 93.0 & 2.3 / 91.1 \\
Pairwise, mixed-cat.\ training & Partial & 9.9 / 66.8 & 8.5 / 70.8 & 9.7 / 67.4 \\
\bottomrule
\end{tabular}
}
\end{table}

\begin{figure*}[h]
\centering
\begin{subfigure}[t]{0.38\textwidth}
\centering
\includegraphics[width=\linewidth]{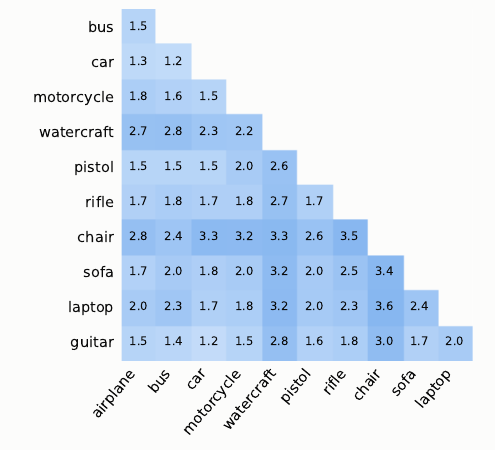}
\caption{Canonical (composed), complete objects}
\label{fig:appendix_crosscat_canon_full}
\end{subfigure}\hspace{1.5em}
\begin{subfigure}[t]{0.38\textwidth}
\centering
\includegraphics[width=\linewidth]{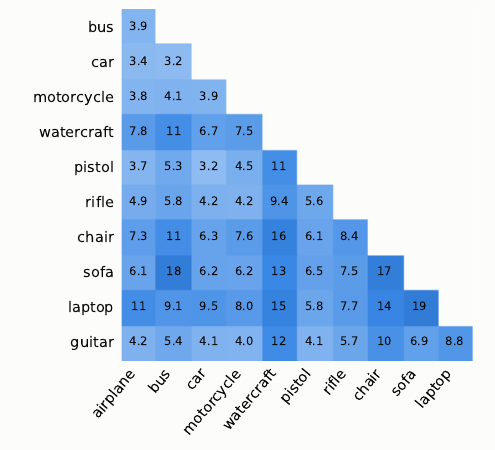}
\caption{Canonical (composed), partial objects}
\label{fig:appendix_crosscat_canon_partial}
\end{subfigure}\\[4pt]
\begin{subfigure}[t]{0.38\textwidth}
\centering
\includegraphics[width=\linewidth]{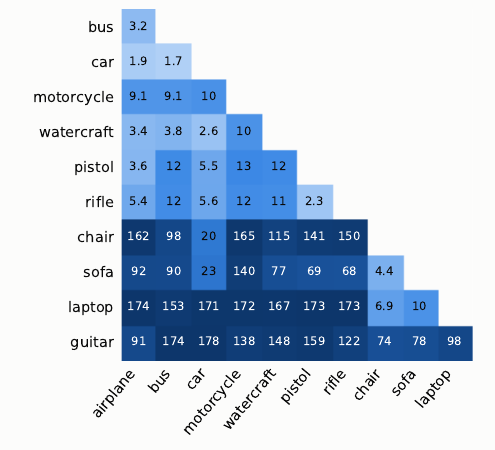}
\caption{Pairwise, same-cat.\ training, complete objects}
\label{fig:appendix_crosscat_pair_full}
\end{subfigure}\hspace{1.5em}
\begin{subfigure}[t]{0.38\textwidth}
\centering
\includegraphics[width=\linewidth]{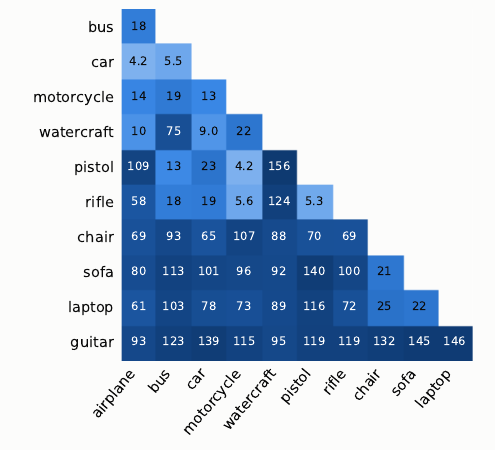}
\caption{Pairwise, same-cat.\ training, partial objects}
\label{fig:appendix_crosscat_pair_partial}
\end{subfigure}\\[4pt]
\begin{subfigure}[t]{0.38\textwidth}
\centering
\includegraphics[width=\linewidth]{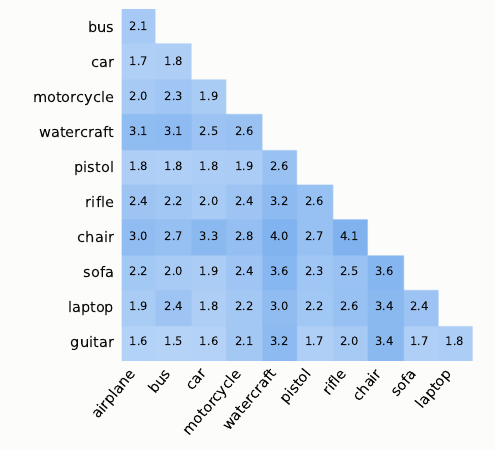}
\caption{Pairwise, mixed-cat.\ training, complete objects}
\label{fig:appendix_crosscat_trained_full}
\end{subfigure}\hspace{1.5em}
\begin{subfigure}[t]{0.38\textwidth}
\centering
\includegraphics[width=\linewidth]{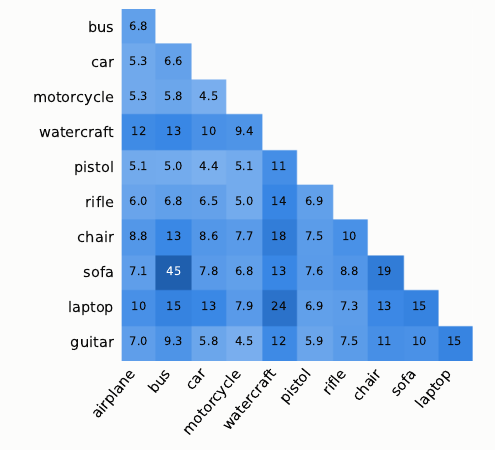}
\caption{Pairwise, mixed-cat.\ training, partial objects}
\label{fig:appendix_crosscat_trained_partial}
\end{subfigure}\\[6pt]
\includegraphics[width=0.45\textwidth]{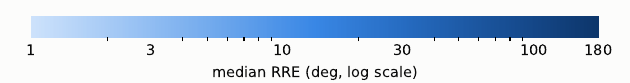}
\caption{\textbf{Cross-category registration.}
Each cell shows the median relative rotation error ($^\circ$)
over its $100$ test pairs; colors use a shared logarithmic
scale (lighter indicates lower error).}
\label{fig:appendix_crosscat}
\end{figure*}

\paragraph{Results.}
\autoref{tab:appendix_crosscat} reports the aggregate
results, with per-pair results in
\autoref{tab:appendix_crosscat_related} and
\autoref{fig:appendix_crosscat}.
The canonical model generalizes across categories
without cross-category training, achieving
$2.2^\circ$ on complete objects and $7.7^\circ$
on partial observations, comparable to its
same-category performance. This follows from its
shared canonical reference, which enables independent
alignment across categories.

In contrast, the pairwise model trained only on
same-category pairs performs poorly across all $55$
combinations, but generalizes to semantically related
categories ($5.5^\circ$ and $13.0^\circ$ on complete
and partial observations, respectively).
Training on mixed-category pairs substantially improves
performance, reducing the overall median error to
$2.4^\circ$ and $9.9^\circ$, respectively, while
largely preserving same-category accuracy.
These results demonstrate that the pairwise formulation
can learn cross-category alignment directly when
trained on mixed-category pairs.

\begin{table}[h]
\centering
\caption{\textbf{Semantically related category pairs.}
Median RRE ($^\circ$, $\downarrow$) /
Acc@15$^\circ$ (\%, $\uparrow$) for five related
category pairs ($100$ test pairs each).
Mean averages the five category-pair results.}
\label{tab:appendix_crosscat_related}
\resizebox{\columnwidth}{!}{
\begin{tabular}{lcccccc}
\toprule
Model & Bus--car & Car--moto. & Bus--moto. & Chair--sofa & Pistol--rifle & Mean \\
\midrule
\multicolumn{7}{l}{\emph{Complete objects}} \\
Canonical (composed)
& 1.2 / 91 & 1.5 / 100 & 1.6 / 93 & 3.4 / 87 & 1.7 / 88 & 1.9 / 91.8 \\
Pairwise, same-cat.\ training
& 1.7 / 94 & 10.0 / 96 & 9.1 / 83 & 4.4 / 88 & 2.3 / 89 & 5.5 / 90.0 \\
Pairwise, mixed-cat.\ training
& 1.8 / 94 & 1.9 / 99 & 2.3 / 96 & 3.6 / 85 & 2.6 / 91 & 2.5 / 93.0 \\
\midrule
\multicolumn{7}{l}{\emph{Partial observations}} \\
Canonical (composed)
& 3.2 / 79 & 3.9 / 92 & 4.1 / 75 & 17.3 / 45 & 5.6 / 76 & 6.8 / 73.4 \\
Pairwise, same-cat.\ training
& 5.5 / 70 & 13.3 / 58 & 19.4 / 43 & 21.4 / 40 & 5.3 / 81 & 13.0 / 58.4 \\
Pairwise, mixed-cat.\ training
& 6.6 / 72 & 4.5 / 90 & 5.8 / 76 & 18.5 / 44 & 6.9 / 72 & 8.5 / 70.8 \\
\bottomrule
\end{tabular}
}
\end{table}

\clearpage

\section{Empirical Equivariance of Semantically Guided Pooling}
\label{sec:appendix_equivariance}

As established in \autoref{sec:method_pool}, semantically
guided pooling preserves $\mathrm{SO}(3)$ equivariance
when its semantic weights are rotation-invariant.
Although our semantic predictor, which recovers DINOv2
features from geometry (\autoref{sec:method_dino}), is trained under
arbitrary rotations to encourage this property,
exact invariance is not guaranteed.
We therefore evaluate three properties: the rotation
invariance of the predicted semantic descriptors, the
equivariance of the global representations obtained by
semantically guided pooling, and the equivariance of the
rotations recovered from these representations by
Procrustes alignment. The latter two are related but not
equivalent: exact feature equivariance implies exactly
equivariant rotation estimates, whereas feature deviations
need not change the recovered rotation.

\paragraph{Evaluation protocol.}
We evaluate our canonical models on $330$ complete
objects and $330$ partial observations ($30$ per
category), applying five independently sampled
$\mathrm{SO}(3)$ rotations to each observation.
For partial inputs, the same depth crop is rotated
together with its normals, without changing the
visible regions or point sampling.
Semantic descriptors are recomputed for each rotation,
yielding $1{,}650$ evaluations per setting.

We measure the relative feature equivariance error
\begin{equation}
E_{\mathrm{eq}} =
\frac{
\left\|
\mathbf{F}(\mathbf{X}\mathbf{R}^\top)
-
\mathbf{F}(\mathbf{X})\mathbf{R}^\top
\right\|_F
}{
\left\|\mathbf{F}(\mathbf{X})\right\|_F+\epsilon
},
\label{eq:eq_error}
\end{equation}
where $\mathbf{F}$ denotes the pooled representation.
We also measure the rotation consistency error, i.e.,
the deviation of the rotation estimator from exact
equivariance,
\begin{equation}
\delta =
\angle\left(
\hat{\mathbf{R}}(\mathbf{X}\mathbf{R}^\top),
\mathbf{R}\hat{\mathbf{R}}(\mathbf{X})
\right),
\label{eq:consistency_error}
\end{equation}
where $\hat{\mathbf{R}}$ is the predicted canonical
rotation and $\angle$ denotes geodesic rotation distance.
Both metrics measure consistency under input rotation,
without requiring ground-truth canonical orientations.

\paragraph{Invariance of the semantic descriptors.}
We first measure the rotation invariance of the predicted
descriptors themselves on $440$ test objects ($40$ per
category): for two independent random rotations of the
same observation, we compute the mean per-point cosine
similarity between the predicted descriptors
(\autoref{tab:appendix_desc_invariance}).
Our descriptors are nearly invariant, with $0.986$ for
complete objects and $0.978$ for partial observations.
For comparison, the pretrained 3D encoders Utonia and
Concerto, evaluated as alternative semantic sources in
\autoref{tab:ablation_main}, are markedly less invariant,
in particular under partial observations ($0.728$ and
$0.708$).

\begin{table}[h]
\centering
\small
\caption{\textbf{Rotation invariance of the semantic descriptors.}
Mean per-point cosine similarity between the descriptors
predicted for two independent random rotations of the same
observation ($1$ = exactly invariant), macro over categories,
with the range over categories in parentheses; $440$ test objects.}
\label{tab:appendix_desc_invariance}
\begin{tabular}{lcc}
\toprule
Semantic source & Complete objects $\uparrow$ & Partial observations $\uparrow$ \\
\midrule
Concerto~\cite{Zhang:NeurIPS:2025:Concerto} & 0.690 (0.650--0.723) & 0.708 (0.675--0.748) \\
Utonia~\cite{Zhang:ICML:2026:Utonia}   & 0.943 (0.921--0.957) & 0.728 (0.599--0.831) \\
Ours & \textbf{0.986} (0.980--0.993) & \textbf{0.978} (0.967--0.985) \\
\bottomrule
\end{tabular}
\end{table}

\begin{table}[h]
\centering
\small
\caption{\textbf{Empirical equivariance of semantically
guided pooling.}
Relative feature equivariance error $E_{\mathrm{eq}}$
and rotation consistency error $\delta$, evaluated on
$330$ observations per setting with five random rotations
each. The final two columns report the percentage of
rotation estimates consistent within the specified
angular threshold.}
\label{tab:appendix_equivariance}
\begin{tabular}{lccccc}
\toprule
Observations
& $E_{\mathrm{eq}}$ med.
& $E_{\mathrm{eq}}$ mean
& $\delta$ med.
& $\delta<5^\circ$
& $\delta<15^\circ$ \\
\midrule
Complete objects
& 0.100 & 0.180 & $0.63^\circ$ & 93.5\% & 96.5\% \\
Partial observations
& 0.145 & 0.289 & $1.43^\circ$ & 77.5\% & 87.6\% \\
\bottomrule
\end{tabular}
\end{table}

\paragraph{Results.}
\autoref{tab:appendix_equivariance} reports the empirical
equivariance errors.
For complete objects, the median feature deviation is
$0.100$, with a median rotation consistency error of
$0.63^\circ$.
For partial observations, these increase to $0.145$
and $1.43^\circ$, respectively, while $87.6\%$
of rotation estimates remain consistent within $15^\circ$.

To isolate the effect of semantic prediction, we repeat
the experiment using the original semantic descriptors
for each rotated observation, thereby enforcing invariant
pooling weights.
This reduces $E_{\mathrm{eq}}$ to approximately $10^{-7}$
and $\delta$ to $0.03^\circ$ in both settings, confirming
equivariance up to numerical precision when the weights
are fixed.
The remaining deviation therefore stems from the
semantic descriptors, which are nearly but not exactly
rotation-invariant (\autoref{tab:appendix_desc_invariance}).
When the descriptors are recomputed for each rotated
input, as at test time, feature deviations are positively
correlated with rotation inconsistency (Spearman
$\rho=0.51$ and $0.65$ for complete and partial observations,
respectively).

Overall, the learned representations exhibit approximate
equivariance, with larger deviations for challenging
partial observations.
Nevertheless, the recovered rotations remain robust to
these deviations, with median rotation consistency errors
of $0.63^\circ$ and $1.43^\circ$ and $96.5\%$ and $87.6\%$
of the estimates consistent within $15^\circ$ for complete
and partial observations, respectively.

\clearpage
\section{Complementarity of Semantic and Equivariant Features}
\label{sec:appendix_complementarity}

We evaluate the contribution of semantic descriptors
and $\mathrm{SO}(3)$-equivariant features to canonicalization
by comparing our model with variants that use either
component independently. All methods are evaluated
using absolute rotation error on the same complete
and partial-object benchmarks.

\paragraph{Experimental configurations.}
We consider three alternatives to our full model:
\begin{itemize}
    \item \textbf{Equivariant only:}
    The vector-neuron encoder with mean pooling instead
    of semantic guidance, followed by Procrustes alignment
    to the learned canonical reference; this is the
    canonical ``$+$ normals (no DINO)'' model of
    \autoref{tab:ablation_main}, with the same results.

    \item \textbf{Equivariant + learned pooling:}
    Our full architecture with a randomly initialized,
    trainable PTv3 replacing the frozen DINOv2-based
    semantic predictor. The PTv3 is trained using only
    the rotation loss, without semantic supervision.
    This isolates the effect of learned pooling
    capacity from that of pretrained semantics.

    \item \textbf{Semantic only:}
    A NOCS-style~\cite{Wang:CVPR:2019:NOCS} model that
    predicts per-point canonical coordinates from frozen
    semantic descriptors and global max- and mean-pooled
    features using an MLP. Rotation is recovered by
    aligning the observed and predicted coordinates using
    Umeyama~\cite{Umeyama:TPAMI:1991}.
    Unlike our method, this variant uses dense per-point
    canonical-coordinate supervision rather than rotation-only
    supervision. We report the variant with global features,
    which outperforms per-point prediction without global
    context ($4.8^\circ$ vs.\ $5.3^\circ$ on complete objects).

\end{itemize}
All variants use the same data splits and optimization
settings.

\begin{table*}[h]
\centering
\small
\caption{\textbf{Complementarity on complete objects.}
Absolute rotation error for single-object canonicalization.
Per-category values are median errors ($^\circ$,
$\downarrow$); Overall is the mean of category medians.
Acc@$k$ denotes macro accuracy within $k^\circ$
(\%, $\uparrow$). Best in \textbf{bold}.
Equivariant only and Ours are the canonical models of
\autoref{tab:ablation_main} and \autoref{tab:main_results}.}
\label{tab:appendix_complementarity_full}
\resizebox{\textwidth}{!}{
\begin{tabular}{lccccccccccc|cccc}
\toprule
Features & Airpl. & Bus & Car & Chair & Guitar & Laptop & Motor. & Pistol & Rifle & Sofa & Water. & \textbf{Overall} & Acc@5 & Acc@15 & Acc@30 \\
\midrule
Equivariant only (mean pooling)
& \textbf{0.6} & \textbf{0.7} & \textbf{0.7} & \textbf{2.0} & 162.5 & \textbf{0.8} & 2.7 & 1.4 & 1.4 & \textbf{1.2} & \textbf{1.8} & 16.0 & 79.0 & 83.9 & 84.6 \\
Equivariant + learned pooling (no DINO)
& \textbf{0.6} & 0.8 & \textbf{0.7} & 2.3 & 0.9 & 0.9 & 2.6 & 1.5 & 1.6 & \textbf{1.2} & 2.0 & 1.4 & 85.9 & 91.7 & 92.3 \\
Semantic only
& 4.1 & 3.4 & 2.2 & 6.4 & 7.7 & 6.4 & 2.2 & 2.0 & 1.9 & 10.6 & 5.3 & 4.8 & 59.6 & 86.0 & 91.5 \\
\midrule
Semantic + equivariant (Ours)
& 0.7 & \textbf{0.7} & 0.8 & 2.3 & \textbf{0.8} & 1.4 & \textbf{1.3} & \textbf{1.0} & \textbf{1.3} & 1.4 & 1.9 & \textbf{1.2} & \textbf{89.8} & \textbf{95.1} & \textbf{95.9} \\
\bottomrule
\end{tabular}
}
\end{table*}

\begin{table*}[h]
\centering
\small
\caption{\textbf{Complementarity on partial observations.}
Absolute rotation error for single-object canonicalization
from partial depth observations.
Metrics follow \autoref{tab:appendix_complementarity_full}.
Best in \textbf{bold}.}
\label{tab:appendix_complementarity_partial}
\resizebox{\textwidth}{!}{
\begin{tabular}{lccccccccccc|cccc}
\toprule
Features & Airpl. & Bus & Car & Chair & Guitar & Laptop & Motor. & Pistol & Rifle & Sofa & Water. & \textbf{Overall} & Acc@5 & Acc@15 & Acc@30 \\
\midrule
Equivariant only (mean pooling)
& 2.4 & 18.2 & 3.0 & 15.8 & 118.8 & 5.3 & 12.0 & 12.4 & 9.2 & 65.3 & 153.5 & 37.8 & 31.5 & 49.1 & 53.9 \\
Equivariant + learned pooling (no DINO)
& 2.3 & 81.2 & 3.0 & 12.4 & 71.2 & 4.3 & 25.7 & 10.5 & 11.8 & 28.3 & 115.2 & 33.3 & 30.7 & 50.5 & 57.0 \\
Semantic only
& 27.6 & 25.5 & 29.2 & 17.1 & 7.1 & 31.0 & 4.5 & 4.0 & 3.5 & 47.0 & 25.8 & 20.2 & 24.4 & 48.2 & 65.5 \\
\midrule
Semantic + equivariant (Ours)
& \textbf{1.6} & \textbf{2.0} & \textbf{1.5} & \textbf{6.9} & \textbf{2.9} & \textbf{4.2} & \textbf{2.6} & \textbf{2.3} & \textbf{2.7} & \textbf{4.8} & \textbf{6.4} & \textbf{3.4} & \textbf{66.3} & \textbf{82.9} & \textbf{86.6} \\
\bottomrule
\end{tabular}
}
\end{table*}

\paragraph{Results.}
\autoref{tab:appendix_complementarity_full} shows that
on complete objects, equivariant features alone are
accurate for most categories but fail on the near-symmetric
guitars ($54.6\%$ of predictions flipped by more than
$150^\circ$), which dominate their Overall error of
$16.0^\circ$. Without guitars, they reach $1.3^\circ$, on par
with our model, although with lower accuracy (Acc@5
$86.9\%$ versus $89.7\%$).
Our model resolves the guitars ($0.8^\circ$), and so does
learned pooling without DINOv2 ($0.9^\circ$), which reaches
$1.4^\circ$ Overall versus $1.2^\circ$ for ours, with lower
accuracy at every threshold.
Semantic features alone are more consistent across
categories but less precise ($4.8^\circ$).
Combining both components achieves the lowest error and
the highest accuracy at all thresholds.

The differences are more pronounced for partial
observations (\autoref{tab:appendix_complementarity_partial}):
equivariant features alone, semantic descriptors alone, and
learned pooling without DINOv2 reach only $37.8^\circ$,
$20.2^\circ$, and $33.3^\circ$, respectively, whereas our full
model achieves $3.4^\circ$ and outperforms all variants in
every category.
Thus, while learned pooling suffices for most complete
objects, pretrained semantics are essential under partial
observations, supporting the complementary roles of
semantic guidance in identifying corresponding structures
and equivariant features in encoding their orientations.

\clearpage
\section{Implementation Details}
\label{sec:appendix_impl}

\paragraph{Input and preprocessing.}
Each observation consists of $N=2{,}048$ points with
3D coordinates only, without color, normals, or category
labels. The semantic predictor receives normalized
coordinates and predicts per-point DINOv2 features
(\autoref{sec:method_dino}), while the equivariant encoder additionally
uses estimated surface normals. Both formulations share
the same feature extraction architecture: the canonical
model processes a single observation, whereas the pairwise
model processes two observations with shared weights.

\paragraph{Input normalization.}
Each observation
$\mathbf{X}=\{\mathbf{x}_i\}_{i=1}^{N}$
is independently centered and isotropically normalized:
\begin{equation}
\begin{aligned}
\boldsymbol{\mu}_X &= \frac{1}{N}\sum_i \mathbf{x}_i,
\qquad
s_X = P_{95}\bigl(\|\mathbf{x}_i-\boldsymbol{\mu}_X\|_2\bigr),\\
\hat{\mathbf{x}}_i &= \frac{\mathbf{x}_i-\boldsymbol{\mu}_X}{s_X},
\end{aligned}
\label{eq:normalization}
\end{equation}
where $P_{95}$ denotes the 95th percentile of
point-to-centroid distances.
Since centering and isotropic scaling preserve
rotation equivariance, the normalization is compatible
with our $\mathrm{SO}(3)$-equivariant encoder, including
for partial observations.

\paragraph{Surface normals.}
Normals are estimated using local PCA over the $16$
nearest neighbors of each point. Their signs are
oriented away from the observation centroid, flipping
$\mathbf{n}_i$ whenever
$\mathbf{n}_i^\top(\mathbf{x}_i-\boldsymbol{\mu}_X)<0$.
This orientation rule preserves rotation equivariance.
The equivariant encoder receives the normalized
coordinates and estimated normals as two vector
channels per point, yielding an input of shape
$(N,2,3)$.

\paragraph{Training observations.}
Complete objects are sampled uniformly from their
surfaces, while partial observations are obtained by
back-projecting perspective depth renders.
For partial inputs, viewing directions are sampled
uniformly on the sphere, with a field of view drawn
from $[45^\circ,70^\circ]$.
A new view is sampled for each object at every epoch.
All observations undergo independently sampled
$\mathrm{SO}(3)$ rotations, and Gaussian noise with
standard deviation $0.005$ is added to normalized
coordinates during training only.
Pairwise training uses different instances of the
same category, each with independent rotations and
views. For mixed-category training
(\autoref{sec:appendix_crosscat}), the second instance's
category is instead sampled uniformly.

\paragraph{Supervision and optimization.}
Both formulations minimize the geodesic rotation loss
\begin{equation}
\mathcal{L}_{\mathrm{geo}}(\mathbf{R},\mathbf{R}^{\mathrm{gt}})
=
\arccos\left(
\frac{\operatorname{tr}
(\mathbf{R}\mathbf{R}^{\mathrm{gt}\top})-1}{2}
\right).
\label{eq:geodesic_loss}
\end{equation}
For pairwise alignment, the target is the relative
rotation $\mathbf{R}_B\mathbf{R}_A^\top$; for
canonicalization, it is the absolute rotation
relative to the canonical frame.
We train separate pairwise and canonical models for
complete and partial observations, each shared across
all training categories.

All pose models are trained for $300$ epochs using
AdamW ($10^{-4}$ learning rate, $0.05$ weight decay)
with cosine decay and a five-epoch warm-up.
Training uses four NVIDIA L40S GPUs (48\,GB), with
batch sizes of $32$ observations for canonicalization
and $16$ pairs for pairwise alignment per GPU.
Training takes approximately $9$ hours for canonical
models and $16$--$19$ hours for pairwise models.
The semantic predictor is trained separately on eight
L40S GPUs for approximately $4$ hours and remains
frozen during pose training.
Checkpoints are selected by the lowest validation
median rotation error.

\paragraph{Truncated geodesic loss.}
Following the five-epoch warm-up, training samples
with rotation errors exceeding $60^\circ$ are excluded
from the geodesic loss. If all samples in a batch
exceed this threshold, the full loss is used.
This reduces the influence of ambiguous orientations,
particularly for symmetric or partially observed
objects with multiple plausible rotations.
The truncation is applied only during training;
all test predictions are included in evaluation.
In a controlled comparison on our canonical model for
partial observations, identical except for the loss, training without truncation increased the
absolute pose error from $3.4^\circ$ to $5.2^\circ$ and reduced
Acc@5 from $66.3\%$ to $55.6\%$.

\clearpage

\end{document}